\documentclass[runningheads]{llncs}
\usepackage[T1]{fontenc}
\usepackage{enumitem}
\setlist[itemize]{label=\textbullet}
\usepackage{newtxtext}       
\usepackage[varvw]{newtxmath}

\usepackage{graphicx}
\usepackage[normalem]{ulem}

\DeclareMathOperator*{\argmin}{arg\,min}
\DeclareMathOperator*{\R}{\mathbb{R}}
\DeclareMathOperator*{\N}{\mathbb{N}}
\DeclareMathOperator*{\cL}{\mathcal{L}}
\DeclareMathOperator*{\prox}{\operatorname{prox}}

\newcommand{\inner}[2]{\langle #1,#2 \rangle}

\usepackage[ruled,vlined,linesnumbered]{algorithm2e}
\SetKwInput{KwInit}{Init}
\SetKwComment{Comment}{$\triangleright$}{}
\usepackage[table]{xcolor}
\usepackage{subcaption}
\usepackage{booktabs}
\usepackage{mathtools}
\usepackage{tabularx}
\usepackage{multicol}
\usepackage{multirow}

\newcommand{\diag}{\operatorname{diag}}

\begin{document}
\title{Likelihood Learning via Measurement Plug-and-Play for Inverse Problems}
\author{Thai Duong Nguyen\inst{1,2}\orcidID{0009-0000-3176-5100} \and
Oleh Melnyk\inst{1}\orcidID{0000-0002-1816-7613} \and
Gabriele Steidl\inst{1}\orcidID{0000-0003-4638-9245}}
\authorrunning{D. Nguyen et al.}
\institute{Institute of Mathematics, Technical University Berlin, Straße des 17. Juni 136, 10623 Berlin, Germany \and
Campus-Institute Data-Science, Georg-August University of Göttingen, Goldschmidtstraße 1, 37077 Göttingen, Germany \\
\email{thai.nguyen@uni-goettingen.de, melnyk@math.tu-berlin.de, steidl@math.tu-berlin.de}}

\maketitle            
\begin{abstract}
Modern data-driven reconstruction mainly focuses on learning regularization. However, high-quality data for training such models is unavailable for many inverse problems. Yet, we often have access to measurements, which we can use to train measurement denoisers instead. We incorporate such a measurement denoiser into the alternating direction method of multipliers, replacing the data-fidelity update akin to Plug-and-Play methods. By parameterizing this measurement denoiser as a gradient step of a learned scalar potential, this approach yields an implicit, noise-adaptive data fidelity term, removing the need to hand-select an optimization scheme for each noise distribution. The resulting reconstruction algorithm is supported by a theoretical convergence analysis for linear and non-linear forward operators. Our experiments show that this approach improves reconstruction performance, in terms of both PSNR and SSIM, over fixed data-fidelity terms in most tested settings when combined with a simple total variation prior, across a range of linear and nonlinear inverse problems including deblurring, computed tomography and coded diffraction imaging.

\end{abstract}
\section{Introduction}

Inverse problems aim to recover the ground truth image $x \in \R^n$ from the observed data $y = N(F(x)) \in \R^m$, where $F: \R^n \to \R^m$ denotes the forward mapping and $N: \R^m \to \R^m$ the noise model depending on the specific task. To this extent, this can often be solved via the minimization of a variational problem
\begin{equation} \label{eq: VarProblem}
    \ell(F(x), y) + \alpha R(x),
\end{equation}
where $\ell: \R^m \times \R^m \to \R_+$ denotes the data fidelity term, $R : \R^n \to \R_+$ is the regularization term and $\alpha \ge 0$ controls the regularization strength. 

The data fidelity $\ell$ is commonly defined by the underlying noise distribution of the measurements and is chosen to be the corresponding negative log-likelihood. A mismatch between the assumed and true noise model can cause undesirable reconstruction artifacts. On the other hand, depending on the noise model, minimizing $\ell$ demands specific optimization algorithms, which introduces further complexity \cite{HUP2023,T2022,WZ2011}.

The role of regularization $R$ is to impose the ``naturalness'' of the reconstructed object by enforcing certain properties. For instance, the total variation (TV) regularizer \cite{ROF1992} promotes gradient sparsity, so the reconstructed object is approximately piecewise constant.    
In recent years, learned reconstruction methods have evolved from an emerging trend into a fundamental approach for imaging inverse problems. In this setting \cite{goujon2026data,mukherjee2024data,RE+2018}, a suitable regularization $R$ is parametrized by a neural network (NN) and trained on data to provide the best performance when minimizing \eqref{eq: VarProblem}. 

An alternative approach, Plug-and-Play (PnP) methods, integrates spatial denoisers into variational splitting algorithms, substituting the regularization steps \cite{C+2016,martin2025pnp,VBW2013}. Under some assumptions, PnP corresponds to an implicitly learned regularizer \cite{FBS2023,HLN2022}. Denoisers can also be trained to be used as a post-processing tool applied to any reconstruction method to remove algorithm-specific artifacts \cite{kang2017deep,SAH2019}. We refer interested readers to \cite{habring2024neural,HW+2026,MN2026,mukherjee2023learned} for a broader overview on data-driven regularization methods. 

Despite showcasing state-of-the-art reconstruction capability, training of such regularizers typically requires a large number of high-quality reconstructed objects. In specialized domains, such as computed tomography (CT) or diffraction imaging, such datasets are not always available.

While standard PnP paradigms focus on the regularizer, modifying the data-fidelity term has received comparatively little attention. Prior approaches in this direction include auto-tuned formulations for deblurring \cite{TR2017}, unrolled architectures learning both proximal operators \cite{APS2019}, and cascaded networks with learned data terms \cite{DPS+2018}. 
In parallel, since measurements are readily accessible, another line of work trains models directly in the measurement space, such as measurement denoisers \cite{balogh2026comparative,ma2026wavelet,TR2017,W2024}. These are typically used as a preprocessing step before solving \eqref{eq: VarProblem} with $L_2$-data fidelity corresponding to Gaussian noise. Consequently, one can see them as learned variance-stabilization methods stemming from the Anscombe transform \cite{A1948}.   

\vspace{-1.0em}
\subsubsection{Contributions and Outlines} 
In this work, we propose the Measurement PnP (MPnP) method based on the alternating direction method of multipliers (ADMM) framework. 
Analogous to the difference between learned post-processing and PnP methods, instead of a single sharp denoising step as preprocessing, we incorporate gradual measurement denoising into the reconstruction process.

Our contributions can be summarized as follows:
\begin{itemize}
    \item The proposed model can be trained directly on measurement data without requiring ground-truth images, exploiting the relative abundance of measurements over objects.
    \item With the Gradient-step (GS) denoiser NN architecture \cite{HLN2021,HLN2022}, our measurement denoiser corresponds to an implicitly defined data fidelity.
    \item Inspired by \cite{H2023}, we provide a (subsequential) convergence analysis, under the assumption that the forward mapping $F$ is linear.
    \item We illustrate the performance of the proposed algorithm on various imaging inverse problems, including deblurring, CT, and phase retrieval with coded diffraction patterns, which is an inherently non-linear task, with various noise distributions.
\end{itemize}
The remainder of the paper is organized as follows. In Section \ref{section: Methods}, we introduce and discuss the proposed algorithm, including convergence analysis for linear forward mapping. In Section \ref{section: Numerics}, numerical experiments with implementation details and discussions are provided. Section \ref{section: Conclusion} concludes the paper.

\section{Proposed Methods} \label{section: Methods}
\subsection{Learning Data Fidelity for Measurement Denoising} \label{subsection: Learning Data Fidelity}
Let $y \in \R^m$ be an observed measurement. We introduce an auxiliary variable $z \in \R^m$ in \eqref{eq: VarProblem} such that $z = F(y)$.
This yields the following (possibly non-linear) constrained optimization problem 
\begin{equation} \label{eq: BaseMPnP-Problem}
    \ell(z, y) + \alpha R(x) \quad \text{s.t. }  z = F(x).
\end{equation}
The corresponding augmented Lagrangian is given by
\begin{equation}\label{eq: Lagrange}
    \mathcal{L}_\lambda(z,x,b) = \ell(z,y) + \alpha R(x) + \frac{\lambda}{2}\left\| z - F(x) + b \right\|_2^2 - \frac{\lambda}{2} \left\|b \right\|^2,
\end{equation}
with step size $\lambda > 0$ and (scaled) dual variable $b \in \mathbb{R}^m$. We use the shorthand notation $\mathcal{L} \coloneqq \mathcal{L}_1$. The resulting ADMM method is given by the update steps
\begin{subequations}
\label{eq: ADMM-iterations}
\begin{align}
    \label{itm: ADMM-Meas1}
    z^{(k+1)} &\in \argmin_{z\in \R^m} \ell(z,y) + \frac{\lambda}{2}\| z - F(x^{(k)}) + b^{(k)}\|_2^2  = \operatorname{prox}_{\frac{1}{\lambda}\ell(\cdot, y)}(F(x^{(k)}) - b^{(k)}),  \\
    \label{itm: ADMM-Meas2}
    b^{(k+1)} &= b^{(k)} + z^{(k+1)} - F(x^{(k)}), \\
    \label{itm: ADMM-Meas3}
    x^{(k+1)} &\in \argmin_{x \in \mathbb{R}^d} \alpha R(x) + \frac{\lambda}{2}\| z^{(k+1)} - F(x) + b^{(k+1)}\|_2^2.
\end{align}
\end{subequations}
The $x$-update corresponds to inverse problem with $L_2$-data fidelity corresponding to Gaussian noise and a measurement $z^{(k+1)} + b^{(k+1)}$.  
The $z$-update performs denoising in the measurement space with anchor point $F(x^{(k)}) - b^{(k)}$. This motivates replacing the proximal mapping in \eqref{itm: ADMM-Meas1} with a \emph{conditional} learned measurement denoiser $D_\theta$, yielding Algorithm \ref{alg: PnP-ADMM}.  

Since the proximal mapping explicitly depends on $\lambda$, this would imply that the denoiser has to depend on it. To simplify this dependency, we set $\lambda = 1$, essentially dividing by $\lambda$ in \eqref{eq: Lagrange}, and parametrize denoiser by a denoising strength $\sigma$, $D_\theta =  D_{\theta, \sigma}$. Therefore, our denoiser is non-blind and for optimal performance of Algorithm \ref{alg: PnP-ADMM} we tune $\alpha$ and $\sigma$ as hyperparameters. Since $D_\theta$ operates in the measurement space, ground-truth objects are not required for training. 

\begin{algorithm}
\caption{PnP with Measurement Denoising (MPnP)}
\label{alg: PnP-ADMM}
\KwIn{$f = \ell(\cdot, y)+ \alpha R$ with regularization parameter $\alpha >0$, number of iterations $K$, (non-blind) measurement denoiser $D_\theta$, measurement $y$, forward operator $F$.}
\KwInit{$z_0 \in \R^m$, $b_0 \in \R^m$, denoising noise level $\sigma$.} 
\For{$k = 0, 1, \dots, K$}{
$z^{(k+1)}  = D_\theta \left(F(x^{(k)}) - b^{(k)}, y\right)$   \Comment*[r]{\small\hspace{0.01cm} Measurement denoising step}
$b^{(k+1)} = b^{(k)} + z^{(k+1)} - F(x^{(k)})$  \; 
$x^{(k+1)} \in \argmin_{x \in \R^d} \alpha R(x) + \frac{1}{2}\|z^{(k+1)} - F(x) + b^{(k+1)} \|^2 $ 
}
\KwOut{$\hat x = x^{(K)}$.}
\end{algorithm}

To argue that Algorithm \ref{alg: PnP-ADMM} yields a convergent and interpretable optimization scheme, we use the extended characterization of proximal operators in \cite{GN2020}. With an appropriate choice of architecture, it allows us to write $D_\theta(\cdot, y) = \prox_{\ell_\theta(\cdot, y)}$ 
for an implicitly learned data fidelity term $\ell_\theta$. As a result, Algorithm \ref{alg: PnP-ADMM} is an ADMM algorithm for \eqref{eq: VarProblem} with $\ell$ replaced by $\ell_\theta$. 

Namely, for this theoretical framework, we use gradient-step denoiser architecture \cite{HLN2022} and parameterize $D_\theta(\cdot, y)$ as the gradient of $\nabla_w \varphi_\theta(\cdot, y)$ of
\begin{equation} \label{eq: ScalarMapping}
    \varphi_\theta(\cdot, y): {\R}^m \rightarrow {\R}, \; w \mapsto \frac{1}{2}\|w\|_2^2 - g_\theta(w, y), \quad \text{with}\quad g_\theta(\cdot, y) = \frac{1}{2}\|\cdot - (\Phi_\theta +y) \|_2^2
\end{equation}
where $\nabla_w$ denotes the gradient with respect to the first argument, and $\Phi_\theta$ a convolutional NN. Following the Least-Squares Residual Regularizer (LSRR) \cite{ZLWK2023} and residual learning framework \cite{KXSJ2015,ZWSL2017}, $\Phi_\theta$ learns the residual between an input and the corresponding noiseless measurement, so that noiseless measurements are characterized as fixed points of $\Phi_\theta + y$. 

Under additional assumptions on potential $g_\theta$, denoiser $D_\theta$ inherits the properties of its unconditional counterpart \cite{HLN2022}, though only with respect to its first argument, with constants that may depend on measurement $y$.
\begin{proposition}[Properties of Conditional Gradient-Step Denoiser] \label{prop: CondGSDenoiser}
\hfill\newline
    Let $g_\theta: \R^m \times \R^m \to \R$ be such that $g_\theta(\cdot, y) \in C^{k+1}(\R^m)$ for some $k \geq 1$ and all $y \in \R^m$. Moreover, assume that $g_\theta$ has $L$-Lipschitz continuous gradient with respect to its first argument, with $L < 1$ for all $y\in \R^m$.
    Let the potential $\varphi_\theta$ be as in \eqref{eq: ScalarMapping}, and let the conditional denoiser $D_\theta: \R^m \times \R^m \rightarrow \R^m$ be given by $D_\theta(w,y) = w - \nabla_w g_\theta(w , y)$. Fix $y\in \R^m$. 
    Then the following statements hold:
    \begin{enumerate}
        \item \label{itm: MainThm1-1}
        The potential $\varphi_\theta(\cdot, y)$ is $(1-L)$-strongly convex.
        \item \label{itm: MainThm1-2}
        There exists a function $\ell_\theta(\cdot, y): \R^m \rightarrow \widebar{\R}$ such that $D_\theta(w, y) = \prox_{\ell_\theta(\cdot, y)}(w)$. Moreover, $\ell_\theta(\cdot, y) + \frac{L}{2(1+L)}\|\cdot\|^2$ is convex.
        \item \label{itm: MainThm1-3}
        $D_\theta(\cdot, y)$ is bijective on $\R^m$. Moreover, there exists a constant $K_y \in \R$ such that
        \begin{align} \label{eq: Explicit_Representation}
      \ell_\theta(w, y) = g_\theta\big(D^{-1}_\sigma(w, y), y\big) - \frac{1}{2} \big\|w - D^{-1}_\sigma(w, y) \big\|^2 + K_y, \quad \text{for all } w \in {\R}^{m}.
        \end{align}
        \item \label{itm: MainThm1-4}
        The implicit operator satisfies $\ell_\theta(w, y) \geq g_\theta(w, y) + K_y$ for all $w \in \R^m$, with $K_y$ the constant as in part \ref{itm: MainThm1-3}.
        \item \label{itm: MainThm1-5}
        $\ell_\theta(\cdot, y) \in C^{k}(\R^m)$, and $\ell_\theta(\cdot, y)$ has $\frac{L}{1-L}$-Lipschitz continuous gradient.
    \end{enumerate}
\end{proposition}
\begin{proof}
The proof follows the line of \cite[Proposition 3.1]{HLN2022}. We first establish the proximal representation and then show that the proximal mapping is single-valued.

\begin{enumerate}
\item \label{itm: MainThm1-1}
By assumption, $\varphi_\theta(\cdot,y)\in C^{k+1}(\R^m)$.
Since $\nabla_w g_\theta(\cdot,y)$ is $L$-Lipschitz, for all
$w,z\in\R^m$,
\begin{align*}
    \langle \nabla_w^2\varphi_\theta(w,y)z,z\rangle
    = \|z\|^2-\langle \nabla_w^2g_\theta(w,y)z,z\rangle 
    \geq (1-L)\|z\|^2.
\end{align*}
Thus $\varphi_\theta(\cdot,y)$ is $(1-L)$-strongly convex.

\item
By convexity of $\varphi_\theta(\cdot,y)$,
\cite[Theorem 4]{GN2020} yields a function
$\ell(\cdot,y)\colon\R^m\to\widebar{\R}$ such that
$D_\sigma(w,y)\in\prox_{\ell(\cdot,y)}(w)$ for every $w\in\R^m$.
By the definition of $D_\sigma$,
\begin{align*}
    \|D_\sigma(z,y)-D_\sigma(w,y)\|
    \leq \|z-w\|
        +\|\nabla_w g_\theta(z,y)-\nabla_w g_\theta(w,y)\| \leq (1+L)\|z-w\|.
\end{align*}
By \cite[Proposition 2]{GN2020},
$\ell(\cdot,y)+\frac12\bigl(1-\frac{1}{1+L}\bigr)\|\cdot\|^2$
is convex. Hence $\ell(\cdot,y)$ is $\frac{L}{1+L}$-weakly convex.

\item \label{itm: MainThm1-3}
The weak convexity bound implies that the objective in $\prox_{\ell(\cdot,y)}(w)$,
\begin{equation}\label{eq: prox obj}
\ell(z,y)+\frac12\|z-w\|^2    
\end{equation} 
is $\frac{1}{1+L}$-strongly convex. Its minimizer $D_\sigma(w,y)$ is therefore unique. Since $D_\sigma(\cdot,y)=\nabla_w\varphi_\theta(\cdot,y)$, strong convexity gives
\begin{equation*}
 \langle D_\sigma(w,y)-D_\sigma(v,y),w-v\rangle
    \geq (1-L)\|w-v\|^2,
\end{equation*}
which implies injectivity. For any $z\in\R^m$, the function $w\mapsto\varphi_\theta(w,y)-\langle w,z\rangle$ is strongly convex
and has a unique minimizer $\hat w$. By Fermat's rule \cite[Theorem 10.1]{R1998},
\begin{equation*}
    D_\sigma(\hat w,y)=\nabla_w\varphi_\theta(\hat w,y)=z,
\end{equation*}
so $D_\sigma(\cdot,y)$ is surjective. Moreover, its Jacobian $I-\nabla_w^2g_\theta(w,y)$ is positive definite by the Hessian bound in part~\eqref{itm: MainThm1-1}. Thus the inverse function theorem gives $D_\sigma^{-1}(\cdot,y)\in C^k(\R^m)$. By \cite[Theorem 4]{GN2020}, there is a constant $K$ such that
\begin{align}
    \label{eq: expression_MainThm1}
    \ell(D_\sigma(w,y),y)
    &= \langle w,D_\sigma(w,y)\rangle
       -\tfrac12\|D_\sigma(w,y)\|^2-\varphi_\theta(w,y)+K.
\end{align}
Setting $z=D_\sigma(w,y)$ and substituting the definition of $\varphi_\theta$ gives
\begin{align*}
    \ell(z,y)
    &= \langle w,z\rangle-\tfrac12\|z\|^2-\tfrac12\|w\|^2
       +g_\theta(w,y)+K \\
    &= g_\theta(D_\sigma^{-1}(z,y),y)
       -\tfrac12\|z-D_\sigma^{-1}(z,y)\|^2+K.
\end{align*}
\item Since $D_\sigma(w,y)$ minimizes the proximal objective \eqref{eq: prox obj}, comparison
with the point $w$ gives
\begin{align*}
    g_\theta(w,y)+K
    = \ell(D_\sigma(w,y),y)
       +\tfrac12\|D_\sigma(w,y)-w\|^2 \leq \ell(w,y).
\end{align*}
This is the claimed lower bound for $\ell(\cdot, y)$.
\item By part~\eqref{itm: MainThm1-3}, $D_\sigma(\cdot,y)$ is injective
and its inverse is $C^k$, so \cite[Corollary 6]{GN2020} gives $\ell(\cdot,y)\in C^k(\R^m)$. Let $u=D_\sigma(w,y) = w - \nabla_w g_\theta(w,y)$ and $v=D_\sigma(z,y)$. By appling Fermat's rule \cite[Theorem 10.1]{R1998} to the proximal objective \eqref{eq: prox obj}, we get
\begin{equation*}
0 = \nabla_w\ell(u,y) + u - w, 
\quad \text{and} \quad  
\nabla_w\ell(u,y)=w-u=\nabla_w g_\theta(w,y),
\end{equation*}
and similarly $\nabla_w\ell(v,y)=\nabla_w g_\theta(z,y)$. Hence
\begin{align}
    \label{eq: LastPart1_mainthm1}
    \|\nabla_w\ell(u,y)-\nabla_w\ell(v,y)\|
    &\leq L\|w-z\|.
\end{align}
By strong convexity of $\varphi_\theta(\cdot,y)$ and the Cauchy-Schwarz inequality,
\begin{align}
    \label{eq: LastPart2_mainthm1}
    (1-L)\|w-z\|
    &\leq \|D_\sigma(w,y)-D_\sigma(z,y)\|
     = \|u-v\|.
\end{align}
Combining \eqref{eq: LastPart1_mainthm1} and
\eqref{eq: LastPart2_mainthm1} shows that $\nabla_w\ell(\cdot,y)$ is $\frac{L}{1-L}$-Lipschitz.
\end{enumerate}
\end{proof}
Many desirable properties of $\ell_\theta$ thus reduce to a Lipschitz condition on $\nabla_w g_\theta$. Moreover, \eqref{eq: Explicit_Representation} lets us evaluate the objective $\ell_\theta(\cdot, y) + \alpha R$ at the iterates without inverting $D_\theta$, since $D_\theta^{-1}(z^{(k+1)}, y) = F(x^{(k)}) - b^{(k)}$ by the $z$-update \eqref{itm: ADMM-Meas1}. 
\subsection{Convergence Analysis}
Using Proposition \ref{prop: CondGSDenoiser}, we establish convergence for \emph{linear} $F$. Since $\ell_\theta(\cdot, y)$ is not necessarily convex, we rely on the convergence results in \cite{GN2020,H2023,TP2020}. For the detailed proof of convergence of ADMM in the non-convex case, we refer to \cite[Theorem 5.6]{TP2020}.
In the following, $\partial R$ denotes a limiting subdifferential of $R$ \cite[Definition~8.3]{R1998}, and we call a function a KL function if it satisfies the Kurdyka-{\L}ojasiewicz property at every point where the subgradient is nonempty, see \cite{attouch2010proximal} for an overview.

\begin{proposition}[Convergence of MPnP] \label{prop: MainTheorem2}
\hfill\newline
Let $R$ be proper, lsc, and bounded from below, let $F$ be a linear forward mapping, and let $C \coloneqq \{(z,x) \in \R^m \times\R^d: z = F(x)\}$ denote the feasible set. Let $g_\theta$, $D_\theta$ and $\ell_\theta$ be as in Proposition~\ref{prop: CondGSDenoiser} and fix $y \in \R^m$. Suppose that $g_\theta(\cdot, y)$ is bounded from below and that its gradient has Lipschitz constant $L < \frac{1}{2}$ for all $y\in \R^m$. Let $(z^{(k)},x^{(k)}, b^{(k)})_{k\in\N}$ denote the ADMM iterates \eqref{eq: ADMM-iterations} with step size $\lambda = 1$. Then the following hold:
\begin{enumerate}
    \item \label{itm: MainTheorem2-1}
    The sequence $(\mathcal{L}(z^{(k)},x^{(k)}, b^{(k)}))_{k\in \N}$ is non-increasing and convergent. Moreover, the residual vanishes at the rate $\mathcal{O}(1/\sqrt{K})$, in the sense that 
    $$\min_{k = 1, \dots, K} \|z^{(k)} - F(x^{(k)})\| = \mathcal{O}\big(\tfrac{1}{\sqrt{K}}\big).$$
    \item \label{itm: MainTheorem2-2}
    Every cluster point $(z,x,b)$ of $(z^{(k)},x^{(k)}, b^{(k)})_{k \in \N}$ satisfies the KKT conditions:
    $ \bullet \ -b = \nabla \ell_\theta(z, y)$, \quad $\bullet \ -F^T(b) \in \partial R(x)$
    \quad $\bullet \ z - F(x) = 0$ \\
    $\bullet \ \ell_\theta(z,y) + R(x)$ is finite and equals $\lim_{k\rightarrow \infty}\mathcal{L}(z^{(k)},x^{(k)}, b^{(k)})$,
    \item \label{itm: MainTheorem2-3}
    If $(z,x) \mapsto \ell_\theta(z, y) + R(x) + \iota_C(z,x)$ is coercive and both $\ell_\theta$ and $R$ are KL functions, then the sequence $(z^{(k)}, F(x^{(k)}), b^{(k)})_{k \in \N}$ converges. Additionally, if $\ell_\theta(\cdot, y) \in C^1(\R^m)$, then the sequence $(z^{(k)},x^{(k)}, b^{(k)})_{k \in \N}$ is bounded, which implies subsequential convergence. 
\end{enumerate}
\end{proposition} 
Global convergence holds only for $(z^{(k)}, F(x^{(k)}), b^{(k)})_{k \in \N}$. Convergence of $(x^{(k)})_{k\in\N}$ would need stronger assumptions on $F$, such as (local) stability, i.e., (local Lipschitz) continuity of the inverse $F^{-1}$, which is rarely satisfied in inverse problems.
 
Furthermore, the coercivity in Proposition~\ref{prop: MainTheorem2} can be enforced by adding $\frac{\xi(1-L)}{2}\|\cdot\|_2^2$ to $g_\theta(\cdot,y)$ for some $\xi \in (0,1)$, preserving a Lipschitz continuous gradient with $L < 1$. We can control the denoiser's Lipschitz constant of the gradient to achieve the required bound on $L$ via relaxation 
\begin{equation} \label{eq: relaxationDenoiser}
D^\nu_\theta \coloneqq \nu D_\theta + (1- \nu)\operatorname{Id} 
\quad \text{for} \quad \nu \in (0,\tfrac1{2L}),   
\end{equation}
which is equivalent to scaling the potential while preserving all properties of Proposition~\ref{prop: CondGSDenoiser} with Lipschitz constant $\nu L \in (0,\tfrac12)$. Finally, using Multiblock ADMM \cite{L2022}, both terms of \eqref{eq: VarProblem} can be replaced by implicitly learned functions, enabling MPnP to be combined with conventional PnP.

The established convergence results in Proposition~\ref{prop: MainTheorem2} part \eqref{itm: MainTheorem2-1} also hold for \emph{non-linear} forward operators. In particular, we improve the previously established requirement $L \le 0.376$ in \cite[Theorem 21]{H2023}.

\begin{proposition}[Sufficient descent for non-linear operators]
    \hfill\newline 
    Let $R, g_\theta, D_\theta$ and $\ell_\theta$ be defined as in Proposition~\ref{prop: CondGSDenoiser}, fix $y \in {\R}^m$ and let $F$ be non-linear. Suppose further that $g_\theta(\cdot, y)$ has $L$-Lipschitz continuous gradient for all $y\in \R^m$ and is bounded from below, where $L$ satisfies $L < \tfrac{1}{2}$. Then the sequence $(\mathcal{L}(z^{(k)},x^{(k)}, b^{(k)}))_{k\in \N}$ is non-increasing and convergent. Moreover, the residual vanishes at the rate $\mathcal{O}(1/\sqrt{K})$, in the sense that $\min_{k = 1, \dots, K} \|z^{(k)} - F(x^{(k)})\| = \mathcal{O}\big(\tfrac{1}{\sqrt{K}}\big)$.
\end{proposition}
\begin{proof}
We look at the change of $\cL$ between the subsequent iterates $(z^{(k+1)}, x^{(k+1)}, b^{(k+1)})$ and $(z^{(k)}, x^{(k)}, b^{(k)})$ generated by Algorithm 1. Using $x$-update (4c), we get
\begin{align*}
    \Delta_k & \coloneqq \cL(z^{(k+1)}, x^{(k+1)}, b^{(k+1)}) - \cL(z^{(k)}, x^{(k)}, b^{(k)}) \\ 
    & \leq \cL(z^{(k+1)}, x^{(k)}, b^{(k+1)}) - \cL(z^{(k)}, x^{(k)}, b^{(k)}). 
\end{align*}
Substituting the definition of $\cL$ gives
\begin{align*}
    \Delta^k & \le \ell_\theta(z^{(k+1)}, y) + \alpha R(x^{(k)}) + \inner{b^{(k+1)}}{z^{(k+1)} - F(x^{(k)})}  + \frac{1}{2} \|z^{(k+1)} - F(x^{(k)})\|^2 \\
    &  \quad -  \ell_\theta(z^{(k)},y) - \alpha R(x^{(k)}) - \inner{b^{(k)}}{z^{(k)} - F(x^{(k)})} - \frac{1}{2} \|z^{(k)} - F(x^{(k)})\|^2.
\end{align*}
We can expand $\|z^{(k)} - F(x^{(k)})\|^2$ as
\[
\|z^{(k)} - F(x^{(k)})\|^2 = \|z^{(k)} - z^{(k+1)} \|^2 + 2\inner{z^{(k)} - z^{(k+1)}}{z^{(k+1)} - F(x^{(k)})} +  \|z^{(k+1)} - F(x^{(k)})\|^2.
\]
This yields
\begin{align*}
    \Delta_k & \le \ell_\theta(z^{(k+1)}, y) - \ell_\theta(z^{(k)},y) + \inner{b^{(k+1)}}{z^{(k+1)} - F(x^{(k)})} - \tfrac{1}{2} \|z^{(k)} - z^{(k+1)} \|^2\\
    & \quad - \inner{b^{(k)}}{z^{(k)} - z^{(k+1)}} - \inner{b^{(k)}} {z^{(k+1)} - F(x^{(k)})}  -\inner{z^{(k)} - z^{(k+1)}}{z^{(k+1)} - F(x^{(k)})} \\
    & = \ell_\theta(z^{(k+1)}, y) - \ell_\theta(z^{(k)},y) + \inner{b^{(k+1)} - b^{(k)}}{z^{(k+1)} - F(x^{(k)})} - \tfrac{1}{2} \|z^{(k)} - z^{(k+1)}
    \|^2 \\
    & \quad -\inner{z^{(k)} - z^{(k+1)}}{z^{(k+1)} - F(x^{(k)}) + b^{(k)}}.
\end{align*}
The $b$-update \eqref{itm: ADMM-Meas2} is equivalent to $b^{(k+1)} - b^{(k)} =  z^{(k+1)} - F(x^{k})$, which gives
\begin{align*}
    \Delta_k & \le \ell_\theta(z^{(k+1)}, y) - \ell_\theta(z^{(k)},y) + \inner{b^{(k+1)} - b^{(k)}}{b^{(k+1)} - b^{(k)}} - \tfrac{1}{2} \|z^{(k)} - z^{(k+1)} \|^2 \\
    & \quad -\inner{z^{(k)} - z^{(k+1)}}{b^{(k+1)} - b^{(k)} + b^{(k)}} \\
    & = \ell_\theta(z^{(k+1)}, y) - \ell_\theta(z^{(k)},y) - \inner{z^{(k+1)} - z^{(k)}}{b^{(k+1)}} \\
    & \quad - \tfrac{1}{2} \|z^{(k)} - z^{(k+1)} \|^2 + \|b^{(k+1)} - b^{(k)} \|^2.
\end{align*}

Using that $\ell_\theta \in C^1(\R^m)$ and $\prox_{\ell_\theta(\cdot, y)} = D_\sigma$ by Proposition~\ref{prop: CondGSDenoiser}(2), Fermat's rule \cite[Theorem 10.1]{R1998} for $z$-update \eqref{itm: ADMM-Meas1}, 
\begin{align*}
    z^{(k+1)} \in \argmin_{z \in \R^m}\left\{\ell_\theta(\cdot, y) + \frac{1}{2}\|z - F(x^{(k)}) + b^{(k)}\|^2\right\},
\end{align*}
gives
\begin{align}\label{eq: MainTheorem2-1}
    0 = \nabla \ell_\theta(z^{(k+1)}, y) + z^{(k+1)} - F(x^{(k)}) + b^{(k)}.
\end{align}
Together with the $b$-update \eqref{itm: ADMM-Meas2}, it yields
\begin{align} \label{eq: mainTheomrem2-substep}
    -b^{(k+1)} = \nabla \ell(z^{(k+1)}, y).
\end{align}
As a result, we arrive at
\begin{align}
     \Delta_k & \le \ell_\theta(z^{(k+1)}, y) - \ell_\theta(z^{(k)}, y)  + \inner{\nabla \ell(z^{(k+1)}, y)}{z^{(k)} - z^{(k+1)}}\nonumber   \\
    & \quad + \| \nabla \ell(z^{(k+1)}, y) - \nabla \ell(z^{(k)}, y) \|^2  - \frac{1}{2} \|z^{(k)} - z^{(k+1)}\|^2. \label{eq: tech 1} 
\end{align}
Next, we bound the terms in the first line of \eqref{eq: tech 1} using weak convexity and smoothness of $\ell_\theta$ established in Proposition~\ref{prop: CondGSDenoiser}(2,5). Consider $h(u) \coloneqq \ell_\theta(u, y) + \frac{L}{2(1+L)}\|u\|^2$, then it is immediate that $h$ is convex, since $\ell_\theta$ is $M$-weakly convex and $h$ is (at least) $\tfrac{L}{1-L} + \tfrac{L}{1+L} = \tfrac{2L}{1-L^2}$-smooth. Moreover, the function 
\begin{equation*}
    \Psi_k(u) \coloneqq h(u) - \inner{\nabla h(z^{(k+1)})}{u}
\end{equation*}
is also convex and by Fermat's rule has a minimizer at $u = z^{(k+1)}$. Then, the descent lemma \cite[Theorem 18.15(iii)]{B2017} applied to $\Psi_k$ gives
\begin{align*}
    \Psi_k(z^{(k+1)}) &\leq \Psi_k \biggl(z^{(k)} - \frac{1-L^2}{2L}\nabla \Psi(z^{(k)}) \biggr) \\
    &\leq \Psi_k(z^{(k)}) - \inner{\nabla\Psi_k(z^{(k)})}{\frac{1-L^2}{2L}\nabla \Psi(z^{(k)})} + \frac{1-L^2}{4L} \|\nabla \Psi(z^{(k)})\|^2 \\
    &= \Psi_k(z^{(k)})  - \frac{1-L^2}{4L} \|\nabla \Psi(z^{(k)})\|^2.
\end{align*}
Pluging in the above definitions of $\Psi_k$ and $h$ yields
\begin{align*}
    &\ell_\theta(z^{(k+1)}) + \frac{L}{2(1+L)}\|z^{(k+1)}\|^2 - \inner{\nabla \ell_\theta(z^{(k+1)})+ \frac{L}{1+L}z^{(k+1)}}{z^{(k+1)}} \\
    &\leq \ell_\theta(z^{(k)}) + \frac{L}{2(1+L)}\|z^{(k)}\|^2  - \inner{\nabla \ell_\theta(z^{(k+1)})+ \frac{L}{1+L}z^{(k+1)}}{z^{(k)}}  \\
    & \qquad - \frac{1-L^2}{4L}  \| \nabla h(z^{(k)}) -  \nabla h(z^{(k+1)}) \|^2. 
\end{align*}
Noticing $\inner{z^{(k+1)}}{z^{(k+1)}} = \|z^{k+1}\|^2$ and rearranging the terms gives
\begin{align*}
 &\ell_\theta(z^{(k+1)}) - \ell_\theta(z^{(k)}) + \inner{\nabla \ell_\theta(z^{(k+1)})}{z^{(k)} - z^{(k+1)}} \\
 & \quad \le 
  \frac{L}{2(1+L)} \big(\|z^{(k+1)}\|^2 + \|z^{(k+1)}\|^2 - \inner{ z^{(k+1)}}{z^{(k)}}\big) 
 - \frac{1-L^2}{4L}  \| \nabla h(z^{(k)}) -  \nabla h(z^{(k+1)}) \|^2 \\
 & \quad = \frac{L}{2(1+L)} \|z^{(k+1)} - z^k \|^2 - \frac{1-L^2}{4L}  \| \nabla h(z^{(k)}) -  \nabla h(z^{(k+1)}) \|^2
\end{align*}
With \eqref{eq: tech 1}, it gives
\begin{align*}
    \Delta_k  
    & \leq \bigg( \frac{L}{2(1+L)} - \frac{1}{2}\bigg) \|z^{(k+1)} - z^{{(k)}}\|^2 
    - \frac{1-L^2}{4L}  \| \nabla h(z^{(k)}) -  \nabla h(z^{(k+1)}) \|^2 \\
    & \quad + \| \nabla \ell(z^{(k+1)}, y) - \nabla \ell(z^{(k)}, y) \|^2.
\end{align*}
Now, we set 
\begin{equation}
    v^{(k)} \coloneqq z^{k+1} - z^{k}
    \quad \text{and} \quad 
    u^{(k)} \coloneqq \nabla \ell_\theta(z^{(k+1)}) -  \nabla \ell_\theta(z^{(k)})
\end{equation}
so that $\nabla h(z^{(k+1)}) -  \nabla h(z^{(k)}) = u^{(k)} + \tfrac{L}{1+L} v^{(k)}$ and,
\begin{align}
   \Delta_k &\leq - \frac{1}{2(1+L)} \|v^{(k)} \|^2 
    - \frac{1-L^2}{4L}  \| u^{(k)} + \tfrac{L}{1+L} v^{(k)} \|^2 + \| u^{(k)} \|^2 \nonumber \\
    & = \bigg( - \frac{1}{2(1+L)} - \frac{L(1-L)}{4(1+L)} \bigg) \|v^{(k)} \|^2 + \big( 1 - \frac{1-L^2}{4L} \big) \|u^{(k)}\|^2 - \frac{1-L}{2} \inner{u^{(k)}}{v^{(k)}}. \label{eq: tech 2}
\end{align}
Next, we bound $\inner{u^{(k)}}{v^{(k)}}$ from below by using Baillon-Haddad theorem \cite[Corollary 18.16]{B2017} for a convex and $\tfrac{2L}{1-L^2}$-smooth function $h$. Then, $\frac{1-L^2}{2L} \nabla h$ is firmly nonexpansive and by \cite[Proposition 4.2]{B2017} we get
\[
\| \tfrac{1-L^2}{2L} \big(\nabla h(z^{(k+1)}) - \nabla h(z^{(k)}) \big)\|^2 \leq \inner{ \tfrac{1-L^2}{2L} \big( \nabla h(z^{(k+1)}) -  \nabla h(z^{(k)}) \big)}{z^{(k+1)} - z^{(k)}}, 
\]
which is equivalent to
\[
\| u^{(k)} + \tfrac{L}{1+L} v^{(k)} \|^2 \le  \tfrac{2L}{1-L^2} \inner{u^{(k)} + \tfrac{L}{1+L} v^{(k)}}{v^{(k)}}.
\]
Expanding both sides gives
\begin{align*}
& \|u^{(k)}\|^2  + \frac{2L}{1+L} \inner{u^{(k)}}{v^{(k)}} + \frac{L^2}{(1+L)^2} \|v^{(k)}\|^2 \\
& \qquad \le \frac{2L}{(1-L)(1+L)} \inner{u^{(k)}}{v^{(k)}} + \frac{2L^2}{(1-L)(1+L)^2}\|v^{(k)}\|^2.  
\end{align*}
Rearranging gives
\begin{align*}
\frac{2L}{1+L} \bigg( \frac{1}{1-L} - 1\bigg) \inner{u^{(k)}}{v^{(k)}} 
\ge \|u^{(k)}\|^2 + \frac{L^2}{(1+L)^2} \bigg( 1 -\frac{2}{1-L} \bigg) \|v^{(k)}\|^2. 
\end{align*}
With $\frac{1}{1-L} - 1 = \frac{L}{1-L}$ and $1 -\frac{2}{1-L} = -\frac{1+L}{1-L}$, we obtain
\[
\frac{2L^2}{1-L^2}  \inner{u^{(k)}}{v^{(k)}} 
\ge \|u^{(k)}\|^2 - \frac{L^2}{1-L^2} \|v^{(k)}\|^2,
\] 
or, after multiplication with $\frac{(1-L^2)(1-L)}{4L^2}$, 
\[
\frac{(1-L)}{2}  \inner{u^{(k)}}{v^{(k)}} 
\ge \frac{(1-L^2)(1-L)}{4L^2} \bigg( \|u^{(k)}\|^2 - \frac{L^2}{1-L^2} \|v^{(k)}\|^2 \bigg).
\]
Substituting the obtained bound to \eqref{eq: tech 2} yields
\begin{align*}
    \Delta_k & \le \bigg( - \frac{1}{2(1+L)} - \frac{L(1-L)}{4(1+L)}  \bigg) \|v^{(k)} \|^2 + \bigg( 1 - \frac{1-L^2}{4L} \bigg) \|u^{(k)}\|^2 \\
    & \quad - \frac{(1-L^2)(1-L)}{4L^2} \bigg( \|u^{(k)}\|^2 - \frac{L^2}{1-L^2} \|v^{(k)}\|^2 \bigg) \\
    & = \bigg(\frac{1-L}{4} - \frac{1}{2(1+L)} - \frac{L(1-L)}{4(1+L)}  \bigg) \|v^{(k)} \|^2 \\
    & \quad + \bigg( 1 - \frac{1-L^2}{4L}  - \frac{(1-L^2)(1-L)}{4L^2} \bigg) \|u^{(k)}\|^2.
\end{align*}
The first bracket is
\[
\frac{1-L}{4} - \frac{1}{2(1+L)} - \frac{L(1-L)}{4(1+L)}
= \frac{1 - L^2  - 2  - L +  L^2}{4(1+ L)}
= -\frac{ 1 + L}{4(1+ L)} = -\frac{1}{4}
\]
and the second is
\[
1 -  \frac{1-L^2}{4L}  - \frac{(1-L^2)(1-L)}{4L^2}
= \frac{4L^2 - L + L^3 - 1 + L^2 + L - L^3}{4L^2}
= \frac{5L^2-1}{4L^2}.
\]
Consequently,
\[
\Delta_k \le -\frac{1}{4} \|v^{(k)} \|^2 + \frac{5L^2-1}{4L^2} \|u^{(k)}\|^2.
\]
If $L \le \frac{1}{\sqrt{5}}$, the multiplier in front of $\|u^{(k)}\|^2$ is nonpositive and we can bound $\|u^{(k)}\| \ge 0$ to get a better descent constant. For $L>\tfrac {1}{\sqrt{5}}$ we get $ \frac{5L^2-1}{4L^2} > 0$ and we thus bound $\|u^{(k)}\|^2$ from above. Recall that by Proposition~\ref{prop: CondGSDenoiser}(5) $\nabla \ell_\theta$ is Lipschitz continuous, so that 
\[
\|u^{(k)}\| = \| \nabla \ell_\theta(z^{(k+1)},y) - \nabla \ell_\theta(z^{(k)},y) \|
\le \tfrac{L}{1-L} \|z^{(k+1)} - z^{(k)}\| = \tfrac{L}{1-L} \|v^{(k)}\|.
\]
Therefore, we obtain
\begin{align*}
    \Delta_k & \le - \frac{1}{4} \|v^{(k)}\|^2 + \frac{5L^2-1}{4L^2} \| u^{(k)} \|^2
    \le - \frac{1}{4} \|v^{(k)}\|^2 + \frac{5L^2-1}{4L^2} \frac{L^2}{(1-L)^2} \| v^{(k)} \|^2 \\
    & \quad = - \big( \frac{1}{4} - \frac{5L^2-1}{4(1-L)^2} \big) \| v^{(k)} \|^2
    = - \frac{1 - 2L + L^2 - 5L^2 +1}{4(1-L)^2} \|v^{(k)}\|^2 \\
    & \quad = - \frac{1 - L - 2L^2}{2(1-L)^2} \|v^{(k)}\|^2
    = - \frac{1 - L - 2L^2}{2(1-L)^2} \| z^{(k+1)} - z^{(k)}\|^2 \coloneqq - C \| z^{(k+1)} - z^{(k)}\|^2.
\end{align*}
The roots of $1 - L - 2L^2$ are $-\tfrac{1}{4} \pm \tfrac{3}{4}$ and, thus, for $L < \tfrac{1}{2}$ the constant $C$ is positive, giving the desired descent bound.

Recall $z$-update $z^{(k+1)} = D_\sigma(F(x^{(k)}) -b^{(k)}, y)$. Here $D_\sigma(\cdot, y) = \nabla \varphi(\cdot, y)$, where $\varphi$ is $(1-L)$-strongly convex function by Proposition 
~\ref{prop: CondGSDenoiser}(1). Then, we obtain 
\begin{align}\label{eq: MainTheorem2-7}
    \|z^{(k+1)} - z^{(k)}\|^2 &= \| D_\sigma(F(x^{(k)}) -b^{(k)}, y) - D_\sigma(F(x^{(k-1)}) -b^{(k-1)}, y)\|^2 \nonumber\\
    &\geq (1-L)^2\|F(x^{(k)}) - b^{(k)} - F(x^{(k-1)}) - b^{(k-1)}\|^2.
\end{align}
and
\begin{align}\label{eq: MainTheorem2-8}
    \Delta_k &\leq - C(1-L)^2\|F(x^{(k)}) - b^{(k)} - F(x^{(k-1)}) + b^{(k-1)}\|^2.
\end{align}
By the $b$-update step \eqref{itm: ADMM-Meas2}, we have $b^{(k)}-b^{(k-1)} + F(x^{(k-1)}) = z^{(k)}$, and thus \eqref{eq: MainTheorem2-8} implies
\begin{align} \label{eq: MainTheorem2-9}
    \Delta_k \leq  - C(1-L)^2\|F(x^{(k)}) - z^{(k)}\|^2.
\end{align}

By assumption, $g_\theta$ is bounded from below and thus, by Proposition~\ref{prop: CondGSDenoiser}(4), so is $\ell_\theta$. As a result, we have $\inf_{z,y,b} \cL(z,x,b) > - \infty$. 
Consequently, by taking telescopic sums, we get for $K \ge 1$ 
\begin{align*}
\sum_{k=1}^{K} \|F(x^{(k)}) - z^{(k)}\|^2 
& \le \frac{1}{C(1-L)^2} \sum_{k=1}^{K} -\Delta_k \\
& = \frac{1}{C(1-L)^2} \big( \cL(z^{(1)}, x^{(1)}, b^{(1)}) -\cL(z^{(K+1)}, x^{(K+1)}, b^{(K+1)}) \big) \\
& \le \frac{1}{C(1-L)^2} \big( \cL(z^{(1)}, x^{(1)}, b^{(1)}) - \inf_{z,y,b} \cL(z,x,b) \big).
\end{align*}
Since partial sums are uniformly bounded by a constant, the series converges and its summand $ \|F(x^{(k)}) - z^{(k)}\|^2 $ vanishes. Moreover, we get
\begin{align*}
    \min_{k = 1,\dots,K}\|F(x^{(k)}) - z^{(k)} \|^2 &\leq \frac{1}{K} \sum_{k=1}^{K}\| F(x^{(k)}) - z^{(k)} \|^2 \\
    &\leq \frac{1}{KC(1-L)^2} \left ( \mathcal L(z^{(1)}, x^{(1)}, b^{(1)}) - \inf_{x, z, b} \mathcal L(z, x, b)\right).
\end{align*}
\end{proof}

\section{Numerical Experiments} \label{section: Numerics}
In this section, we evaluate the performance of the proposed algorithm on several imaging inverse problems under various noise regimes. Our implementation relies on the \texttt{deepinv} library \cite{JM2025} and is publicly available on GitHub \footnote{https://github.com/BopGau17/Plug-and-Play-with-Learned-Measurement-Denoiser-.git}.
\subsection{Experimental Setup}
Analogously to \cite{HLN2022}, we choose $\Phi_\theta$ in the definition of $g_\theta$ in \eqref{eq: ScalarMapping} to be a DRUNet \cite{JAFGC2020} with softplus activations, which ensures continuous differentiability of the network. To reduce computational complexity, we halve the number of filters in each down- and upsampling layer to $\{32,64,128,256\}$. We measure denoising quality by PSNR (in dB) and compare reconstructions in PSNR and SSIM \cite{HZ2010,WR2017}. 
\vspace{-0.5em}
\paragraph{\textbf{Datasets.}}
The network is trained only on pairs of noiseless and noisy measurements simulated from $800$ images of the DIV2K dataset \cite{AT2017}. For training, we randomly crop patches of size $128\times 128$ and apply random horizontal and vertical flips as well as rotations by $90^\circ$. The remaining $100$ DIV2K images serve for validation and the CBSD68 dataset \cite{MFT2001} for testing. Validation and test images are center-cropped to $256 \times 256$.

\paragraph{\textbf{Training.}}
Motivated by the training scheme of \cite{HLN2022}, the conditional Tweedie formula \cite{PL+2025}, and denoising score matching \cite{V2011}, we train the network using the mean squared error loss
\begin{equation}\label{eq: training loss}
    \theta^* = \operatorname*{arg\,min}_\theta \mathbb{E}_{(x,y)\sim P_{x,y},\, \sigma \sim \mathcal{U}_{[0,\sigma_{\max}]},\, \epsilon \sim \mathcal{N}(0, \sigma^2 I)} \left[ \left\|D_{\sigma,\theta}(F(x) + \epsilon, y) - F(x) \right\|_2^2\right],
\end{equation}
where $F(x)$ denotes the \emph{noiseless} measurement, $\epsilon$ is simulated Gaussian noise with level $\sigma$, and $y$ is measurement corrupted by a potentially unknown noise distribution. In principle, we do not require ground-truth objects $x$ to evaluate the loss, only noiseless measurements $F(x)$. 

Without the restrictions imposed by the network's architecture, the theoretical minimizer of the loss \eqref{eq: training loss} over all measurable functions $D$ is the conditional expectation $\mathbb{E}[F(x) \mid F(x) + \epsilon, y, \sigma]$ \cite[Section 1.5.5]{B2006}.

The gradient-step structure restricts $D_{\theta}$ to a smaller class of functions, which in general cannot attain this minimizer. Our denoiser therefore approximates it within this finite-dimensional class. 

For training, we set $\sigma_{\max} = 0.075$, as larger values lead to training instability in our experiments. We select the model yielding the best validation PSNR averaged over a grid of noise levels. 

To ensure $L < 1$, where $L$ is the Lipschitz constant of $\nabla_w g_\theta(\cdot, y)$, we perform a second round of training, additionally regularizing with
\begin{equation}\label{eq: RegularizationTerm}
    \mu\max\left\{ 1 - \eta,\ \|J_{\nabla_wg_\theta(\cdot, y)}\|_2 \right\},
\end{equation}
for some $\eta\in (0,1)$ and regularization strength $\mu$. Similarly to \cite{HLN2022,PRTW2020}, we control the spectral norm of the Hessian of $g_\theta$, estimated with $100$ power iterations. After the training, we fine-tune $\nu$ from~\eqref{eq: relaxationDenoiser} on the validation set.

\paragraph{\textbf{Algorithmic Setup}} As in standard ADMM implementations, the $x$-subproblem can be solved inexactly using gradient-based optimization algorithms. In our experiments, we used $5$ iterations of Accelerated Gradient Descent for the linear case \cite{N2013}, and $5$ iterations of Amplitude Flow (AF) for the non-linear case \cite{W2016,XS+2018}. 

\subsection{Linear Inverse Problems}

We first consider linear inverse problems of image deblurring and computed tomography, for which stronger theoretical convergence was established. 
\subsubsection*{Image deblurring}
problem corresponds to the forward map $F(x) = k * x$, where $*$ denotes a (discrete) convolution with kernel $k$. We consider Poisson noise $y \sim \tfrac1\alpha\mathcal{P}(\alpha F(x))$ with distribution parameter $\alpha >0$, where smaller $\alpha$ corresponds to noisier images. Our measurement denoiser is trained on blurred images with a Gaussian blur kernel and Poisson noise with $\alpha = 40$, and we test its denoising performance for $\alpha \in \{10,40,80\}$ with Gaussian kernel shown in Table~\ref{tab:denoising_perf}.
\begin{table}[t!]
    \centering
    \footnotesize
    \caption{Average PSNR (dB) of the measurement denoiser against clean measurements and maximal $\|J_{\nabla_w g_\theta(\cdot,y)}\|_2$  on the CBSD68 dataset for the deblurring task, together with the estimated spectral norm of the Hessian of $g_\theta$.}
    \label{tab:denoising_perf}
    \setlength{\tabcolsep}{6pt}
    \renewcommand{\arraystretch}{1.15}
    \resizebox{\textwidth}{!}{%
    \begin{tabular}{l cc cc cc}
        \toprule
        \multirow{2}{*}{\textbf{Training Type}}
        & \multicolumn{2}{c}{$\alpha = 10$}
        & \multicolumn{2}{c}{$\alpha = 40$}
        & \multicolumn{2}{c}{$\alpha = 80$} \\
        \cmidrule(lr){2-3}
        \cmidrule(lr){4-5}
        \cmidrule(lr){6-7}
        & PSNR & $\|J_{\nabla_w g_\theta(\cdot,y)}\|_2$
        & PSNR & $\|J_{\nabla_w g_\theta(\cdot,y)}\|_2$
        & PSNR & $\|J_{\nabla_w g_\theta(\cdot,y)}\|_2$ \\
        \midrule
        Without regularization
        & $35.773$ & $1.773$
        & $38.620$ & $1.135$
        & $39.401$ & $1.117$ \\
        \midrule
        With regularization ($\mu = 10^{-4}$)
        & $35.964$ & $1.168$
        & $38.734$ & $1.056$
        & $39.372$ & $1.089$ \\

        With regularization ($\mu = 10^{-3}$)
        & $35.847$ & $0.978$ 
        & $38.417$ & $0.921$
        & $39.053$ & $0.914$ \\
        \bottomrule
    \end{tabular}%
    }
\end{table}

\begin{table}[b!]
    \centering
    \renewcommand{\arraystretch}{1.025}
    \footnotesize
\caption{CBSD68 deblurring performance under Gaussian blur and Poisson noise ($\alpha$ varied). Means and standard deviations are reported, with the \textbf{best} and \underline{second-best} TV-prior methods highlighted. The learned fidelity denoiser was trained at $\alpha = 40$.}
    \vspace{5pt}
    \setlength{\tabcolsep}{1.5pt}
    \resizebox{\textwidth}{!}{%
     \begin{tabular}{c@{\hspace{0.15cm}}l@{\hspace{0.25cm}} c@{\hspace{0.15cm}}c @{\hspace{0.25cm}} c@{\hspace{0.15cm}}c @{\hspace{0.25cm}}  c@{\hspace{0.15cm}}c}
       \toprule
\multirow{2}{*}{Kernel} & \multirow{2}{*}{\centering Method} & \multicolumn{2}{c}{$\alpha = 10$} &
\multicolumn{2}{c}{$\alpha = 40$} &
\multicolumn{2}{c}{$\alpha = 80$}  \\
\cmidrule(lr){3-4} \cmidrule(lr){5-6} \cmidrule(lr){7-8}
& &PSNR& SSIM & PSNR & SSIM & PSNR & SSIM\\ 
\midrule
\multirow{12}{*}{
\includegraphics[width=0.085\textwidth]{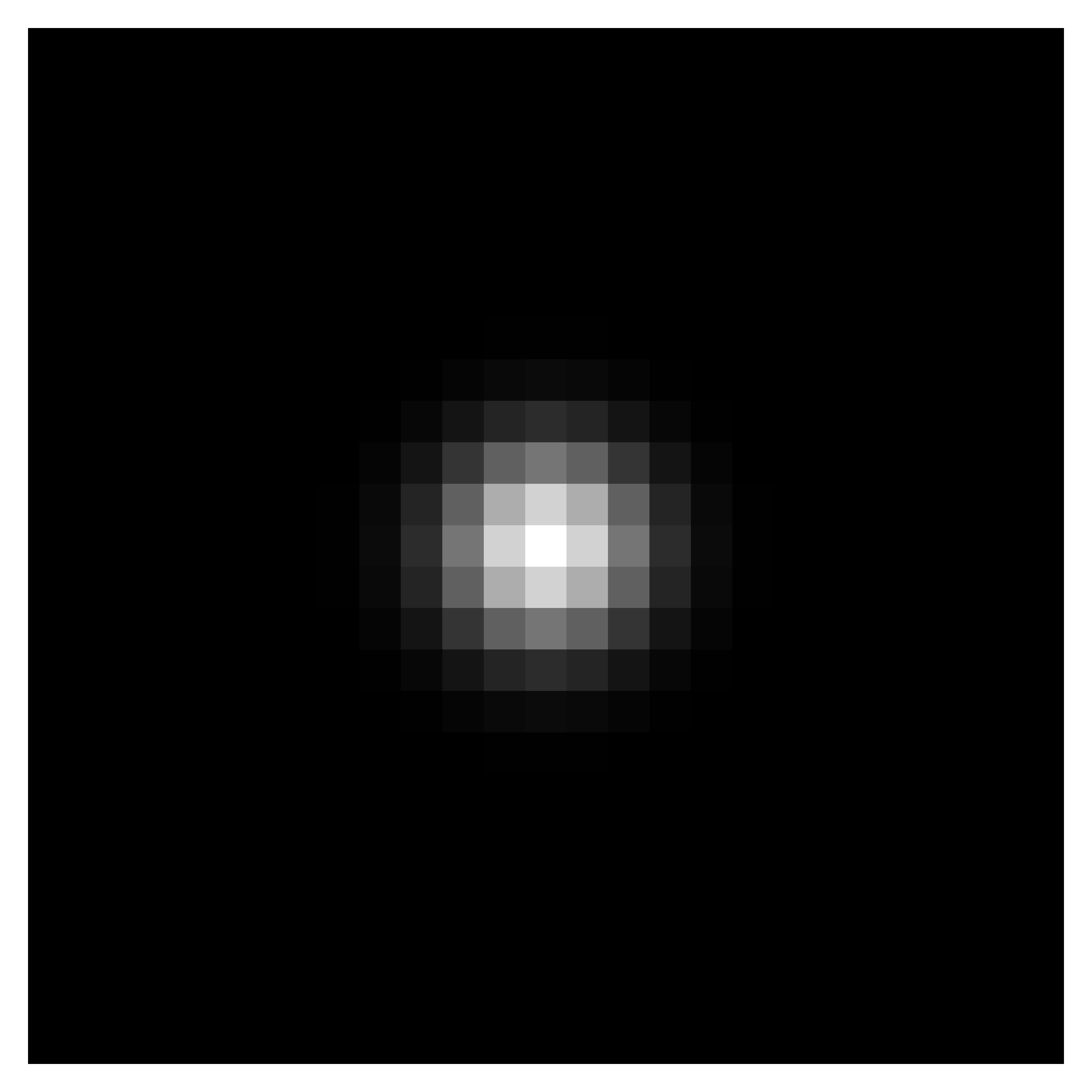}
}& MPnP + TV       
& ${22.514 \scriptstyle{\pm 2.457}}$ & ${0.528 \scriptstyle\pm 0.108}$  
& $\mathbf{24.142 \scriptstyle\pm 3.005}$   & $\mathbf{0.612 \scriptstyle\pm 0.142}$    
& $\mathbf{24.556 \scriptstyle\pm 3.099}$   & $\mathbf{0.641\scriptstyle\pm 0.126}$  \\
& MPnP ($\mu = 10^{-4}$) + TV       
& $\underline{22.739 \scriptstyle{\pm 2.368}}$ & $\underline{0.531 \scriptstyle\pm 0.099}$  
& $\underline{24.022 \scriptstyle\pm 2.916}$   & $\underline{0.611 \scriptstyle\pm 0.124}$   
& ${24.321 \scriptstyle\pm 3.063}$             & {$0.630\scriptstyle\pm 0.128$}  \\
& MPnP ($\mu = 10^{-3}$) + TV       
& $\mathbf{23.061 \scriptstyle\pm{2.686}}$     & $\mathbf{0.563 \scriptstyle\pm 0.129}$  
& ${23.601 \scriptstyle\pm 3.025}$             & ${0.590 \scriptstyle\pm 0.146}$    
& $\underline{24.404 \scriptstyle\pm 3.072}$   & {$0.634\scriptstyle\pm 0.128$}  \\
& Denoised + $L_2$+ TV 
& {$22.317 \scriptstyle\pm 2.227$}   & {$0.521 \scriptstyle\pm 0.098$}      
& $23.578 \scriptstyle\pm 2.581$     & {$0.602 \scriptstyle\pm 0.099$} 
& {$24.196 \scriptstyle\pm 2.813$}   & $\underline{0.636\scriptstyle\pm 0.110}$   \\
& $L_2$ + TV    
& $21.959 \scriptstyle\pm 2.341$      & {$0.499 \scriptstyle\pm 0.111$}    
& {$23.588 \scriptstyle\pm 2.851$}    & $0.583 \scriptstyle\pm 0.128$     
& $24.146 \scriptstyle\pm 3.012$      & $0.614 \scriptstyle\pm 0.129$    \\
& Poisson + TV     
& $21.823 \scriptstyle\pm 2.289$   &  $0.476 \scriptstyle\pm 0.097$      
& $22.669 \scriptstyle\pm 2.684$   &  $0.548 \scriptstyle\pm 0.122$      
& $22.906 \scriptstyle\pm 2.792$   &  $0.570 \scriptstyle\pm 0.130$   \\
& IDBP  
& $20.707 \scriptstyle\pm 2.351$   &  $0.453 \scriptstyle\pm 0.161$    
& $20.594 \scriptstyle\pm 2.301$   &  $0.449 \scriptstyle\pm 0.160$    
& $21.107 \scriptstyle\pm 2.437$   &  $0.460 \scriptstyle\pm 0.158$   \\
\cmidrule(lr){2-8}
& MPnP + PnP 
& {$23.498 \scriptstyle\pm 2.878$}   & {$0.591 \scriptstyle\pm 0.142$}   
& {$24.408 \scriptstyle\pm 3.091$}   & {$0.634 \scriptstyle\pm 0.136$}    
& {$24.701 \scriptstyle\pm 3.149$}   & {$0.649 \scriptstyle\pm 0.132$}   \\
& MPnP ($\mu = 10^{-4}$) + PnP 
& {$23.408 \scriptstyle\pm 2.858$}   & {$0.587 \scriptstyle\pm 0.142$}   
& {$24.001 \scriptstyle\pm 3.117$}   & {$0.610 \scriptstyle\pm 0.146$}    
& {$24.371 \scriptstyle\pm 3.153$}   & {$0.632 \scriptstyle\pm 0.137$}   \\
& MPnP ($\mu = 10^{-3}$) + PnP 
& {$23.488 \scriptstyle\pm 2.905$}   & {$0.589 \scriptstyle\pm 0.142$}   
& {$24.264 \scriptstyle\pm 3.039$}   & {$0.629 \scriptstyle\pm 0.137$}    
& {$24.513 \scriptstyle\pm 3.106$}   & {$0.641 \scriptstyle\pm 0.132$}   \\
& $L_2$ + PnP    
& {$23.265 \scriptstyle\pm 2.647$}   & {$0.580 \scriptstyle\pm 0.121$}     
& {$24.390 \scriptstyle\pm 2.712$}   & {$0.629 \scriptstyle\pm 0.110$}  
& {$24.527 \scriptstyle\pm 2.762$}   & {$0.652 \scriptstyle\pm 0.102$}  \\
& Poisson + PnP \cite{HUP2023}    
& $22.926 \scriptstyle\pm 2.645 $    & $0.549 \scriptstyle\pm 0.145$   
& $24.007 \scriptstyle\pm 2.874$     & $0.606 \scriptstyle\pm 0.137$   
& $24.461 \scriptstyle\pm 2.907$     & $0.634 \scriptstyle\pm 0.125$   \\
        \bottomrule
    \end{tabular}%
    }
    \label{tab: Ergebnisse Deblurring}
\end{table}

{Our algorithm was evaluated for the three trained measurement denoisers. The first does not include Jacobian regularization to control the Lipschitz constant, yielding $L \approx 1.135$ on the test set, while the other two use stronger $\mu = 10^{-3}$ and weaker $\mu = 10^{-4}$ regularization with $L \approx 0.921$ and $L \approx 1.056$, respectively. 
} 
We benchmark against reconstructions with the $L_2$ and Poisson data fidelity terms, as well as the denoising pre-processing baseline. For all methods, we use TV regularizer. 
We also include the performance of the autotuned variant of Iterative Denoising and Backward Projection (IDBP) \cite{TR2017}, which was designed for Gaussian noise. Table~\ref{tab: Ergebnisse Deblurring} summarizes PSNR and SSIM for the resulting reconstructions. 
We also include the performance of the autotuned variant of Iterative Denoising and Backward Projection (IDBP) \cite{TR2017}, which was designed for Gaussian noise.
Table~\ref{tab: Ergebnisse Deblurring} summarizes PSNR and SSIM for the resulting reconstructions. 

In the training setting with a Gaussian blur kernel and $\alpha$, our method with a non-regularized denoiser improves PSNR by $0.5$ dB over both conventional fidelity terms and denoising as pre-processing. For unseen noise levels $\alpha = 10$ and $\alpha = 80$, the performance gain of these models drops to 0.2 and 0.3 dB, respectively, over other methods, while regularized models perform considerably better in high-noise scenarios.

As our trials are based on the DIV2K and CBSD68 datasets, for which an object denoiser is available, we can use PnP with the GSDRUNet denoiser \cite{HLN2022} instead of the TV regularizer to compare measurement and object denoising. We observe that PnP improves PSNR by $0.2$ dB and SSIM by $0.01$--$0.02$ compared to MPnP. Combining MPnP and PnP does not yield a significant improvement for $\alpha = 40$, but for $\alpha = 10$ and $\alpha = 80$ it increases PSNR by $0.24$ and $0.17$ dB compared to $L_2$ loss with PnP.  
\begin{figure}[t!]
    \centering
   \caption{Image deblurring with a camera-shake kernel and Poisson noise ($\alpha = 40$) for all methods. PSNR and SSIM values are reported below each reconstruction.}
    \label{fig:Reconstructions_DB_Motionblur}
    \captionsetup[subfigure]{
        labelformat=simple,
        justification=centering,
        font=tiny,
        labelfont=bf,
        format=plain,
        skip=1pt
    }

    \begin{subfigure}[t]{0.19\textwidth}
        \centering
        \includegraphics[width=\linewidth]{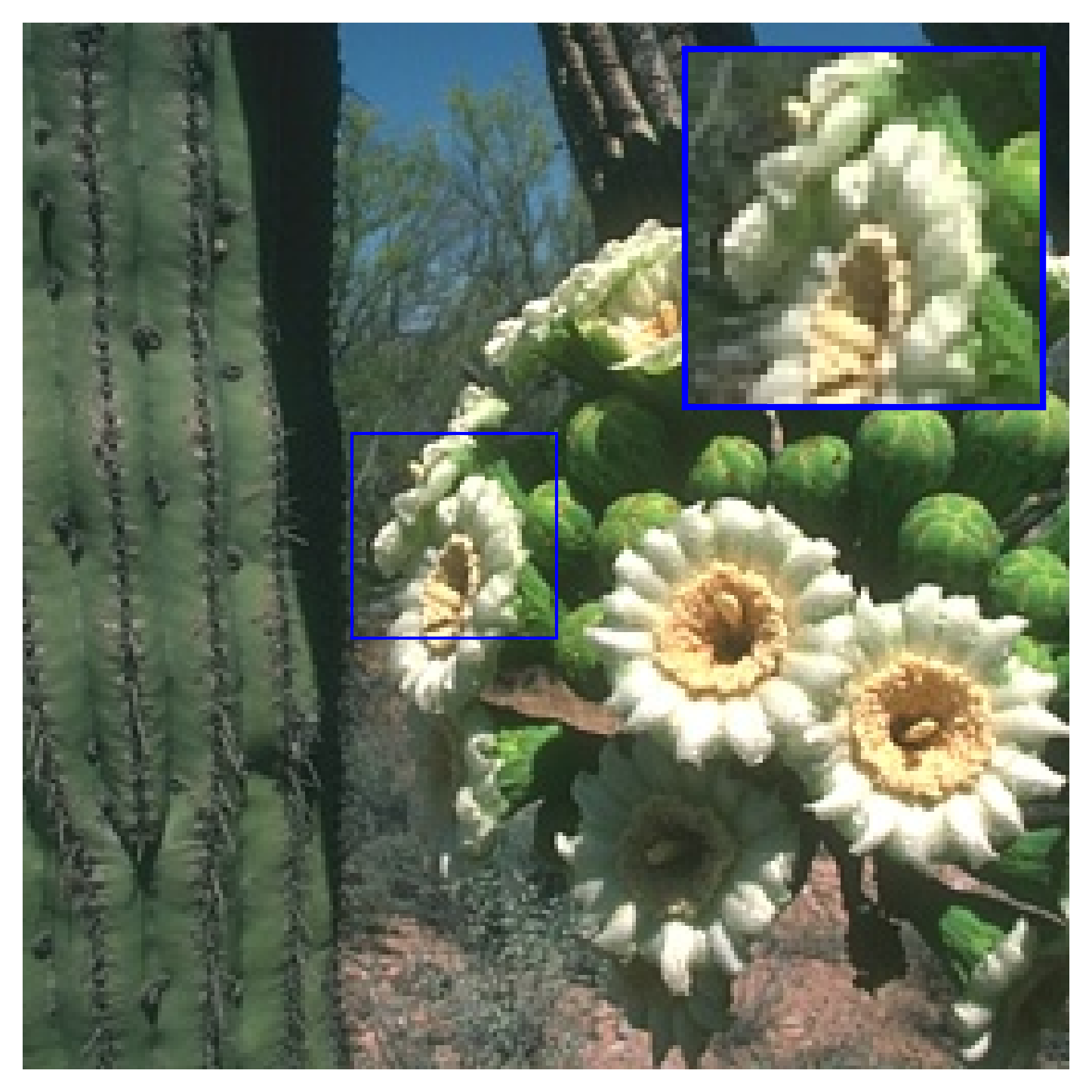}
        \caption{Ground-truth \\ \hfill}
    \end{subfigure}\hfill
    \begin{subfigure}[t]{0.19\textwidth}
        \centering
        \includegraphics[width=\linewidth]{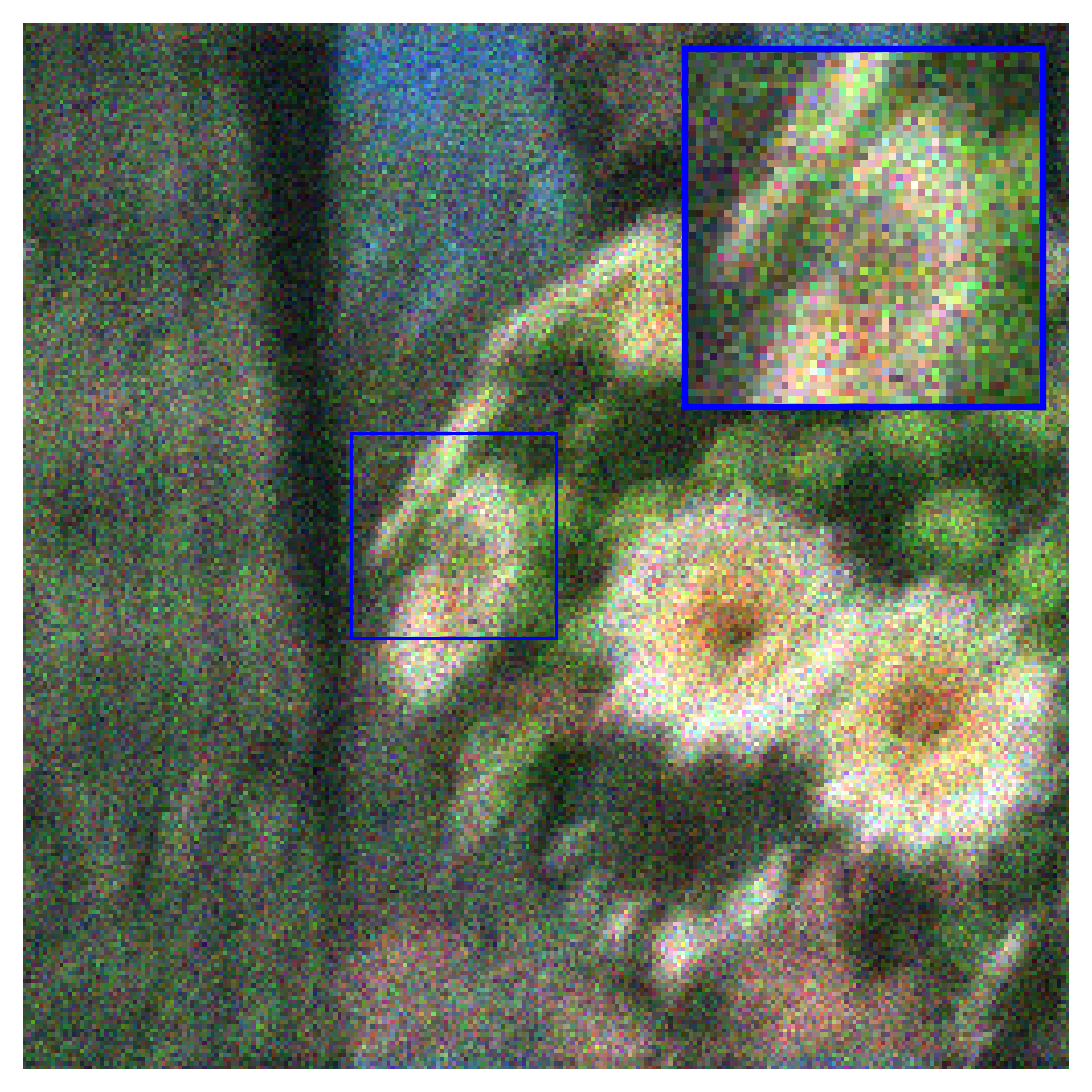}
        \caption{Measurement \\ ($17.128$ dB \& $0.183$)}
    \end{subfigure}\hfill
    \begin{subfigure}[t]{0.19\textwidth}
        \centering
        \includegraphics[width=\linewidth]{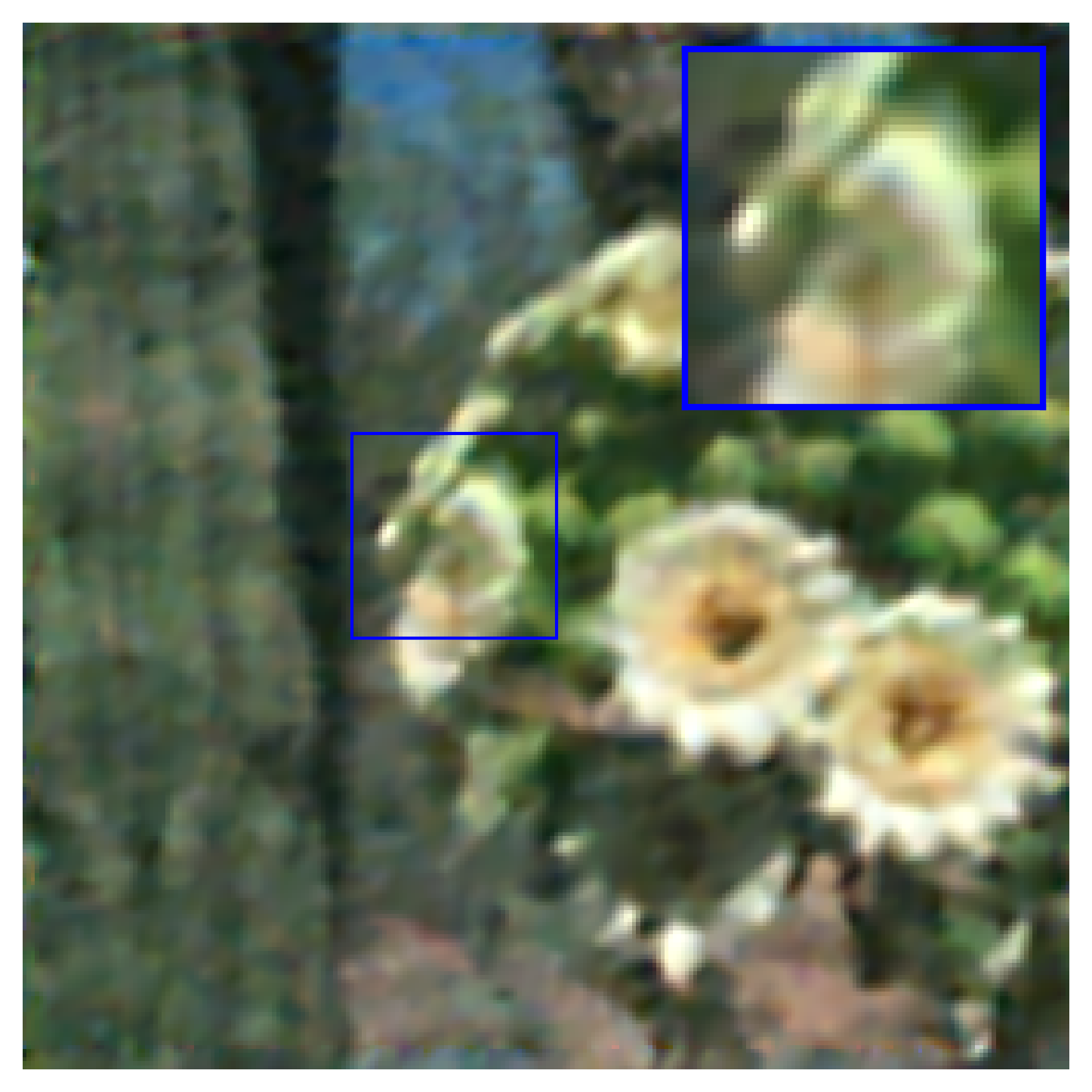}
        \caption{Learned fidelity + TV \\ ($21.776$ dB \& $0.550$)}
    \end{subfigure}\hfill
    \begin{subfigure}[t]{0.19\textwidth}
        \centering
        \includegraphics[width=\linewidth]{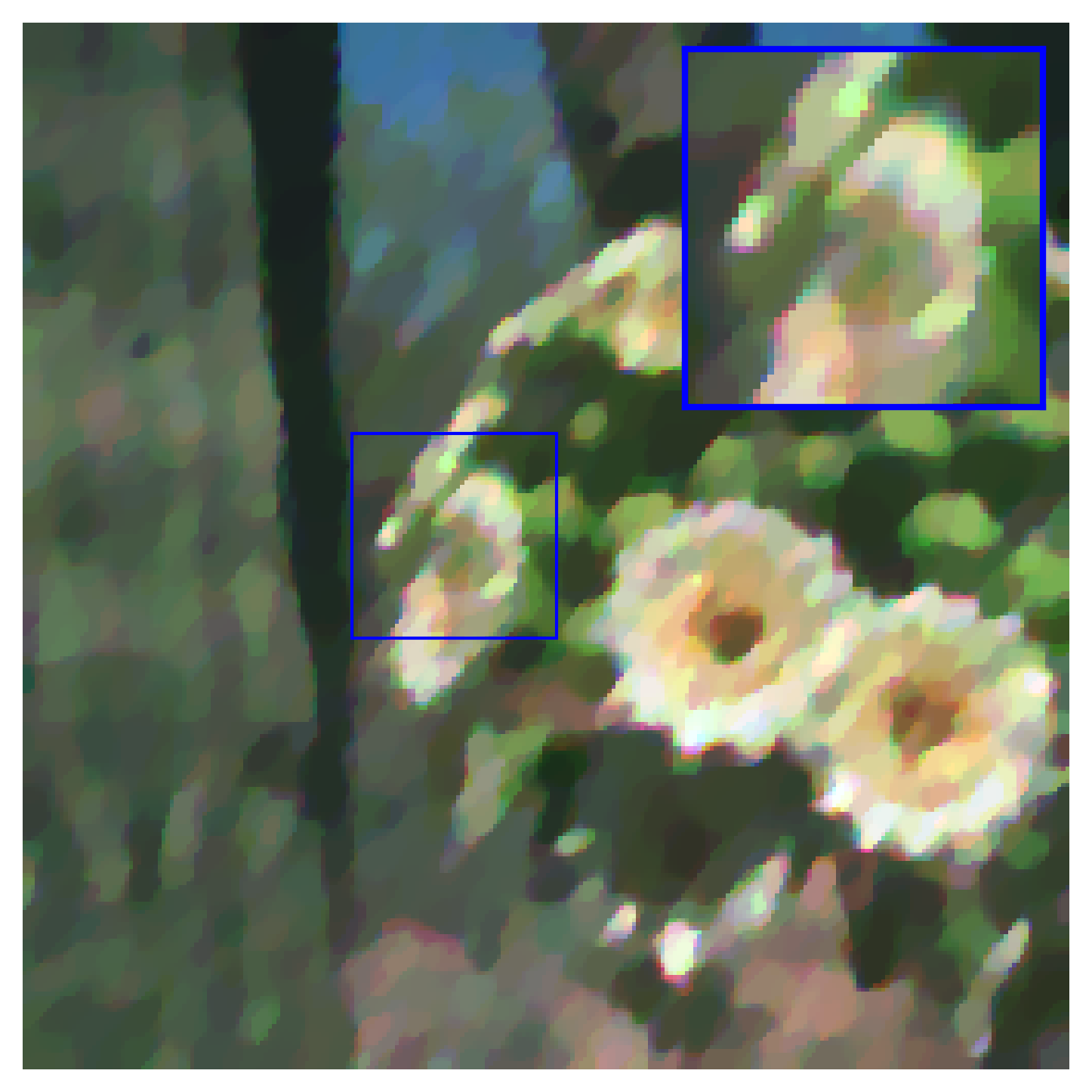}
        \caption{$L_2$ + TV \\ ($21.128$ dB \& $0.518$)}
    \end{subfigure}\hfill
    \begin{subfigure}[t]{0.19\textwidth}
        \centering
        \includegraphics[width=\linewidth]{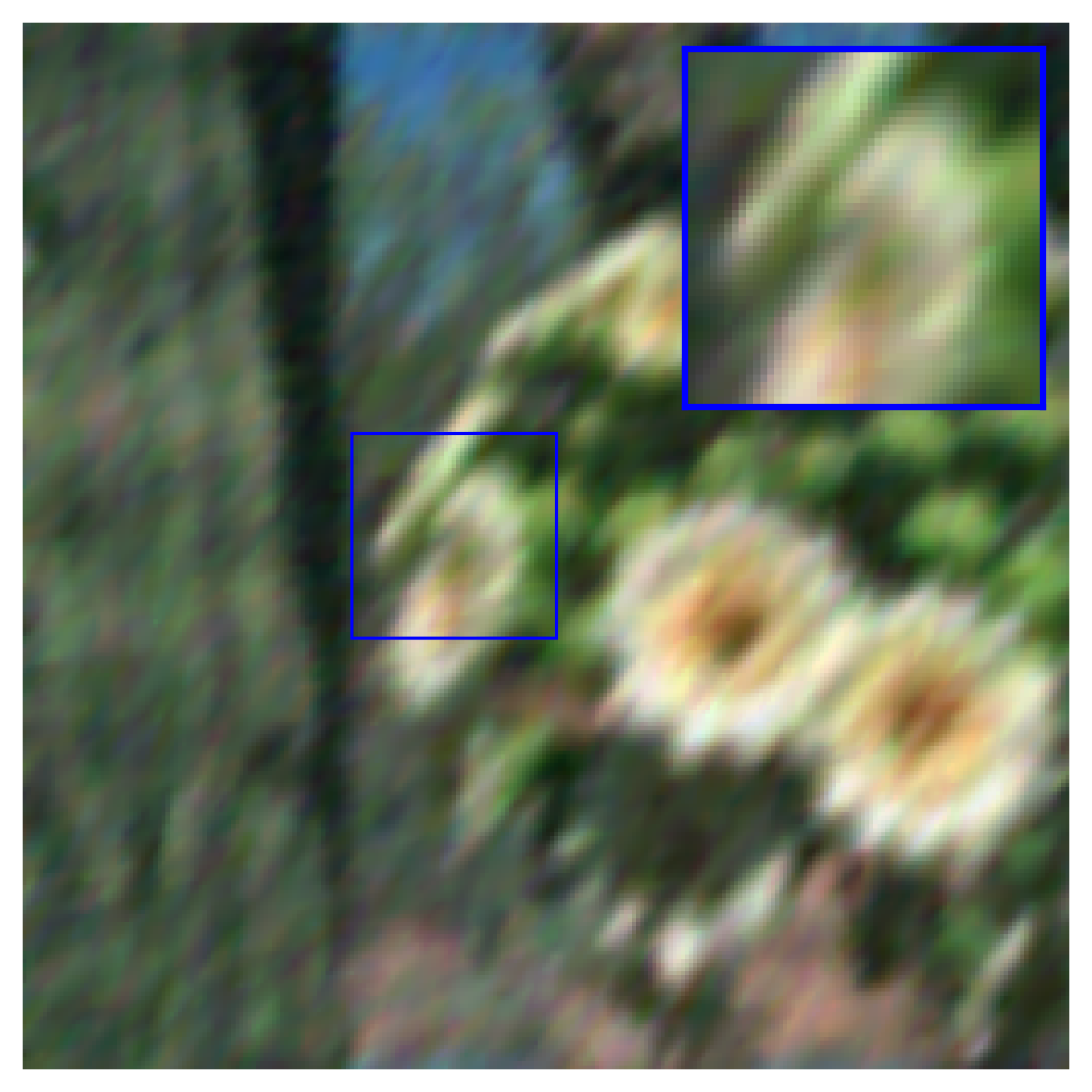}
        \caption{Poisson + TV \\ ($20.413$ dB \& $0.490$)}
    \end{subfigure}

    \par\vspace{4pt}

    \begin{subfigure}[t]{0.19\textwidth}
        \centering
        \includegraphics[width=\linewidth]{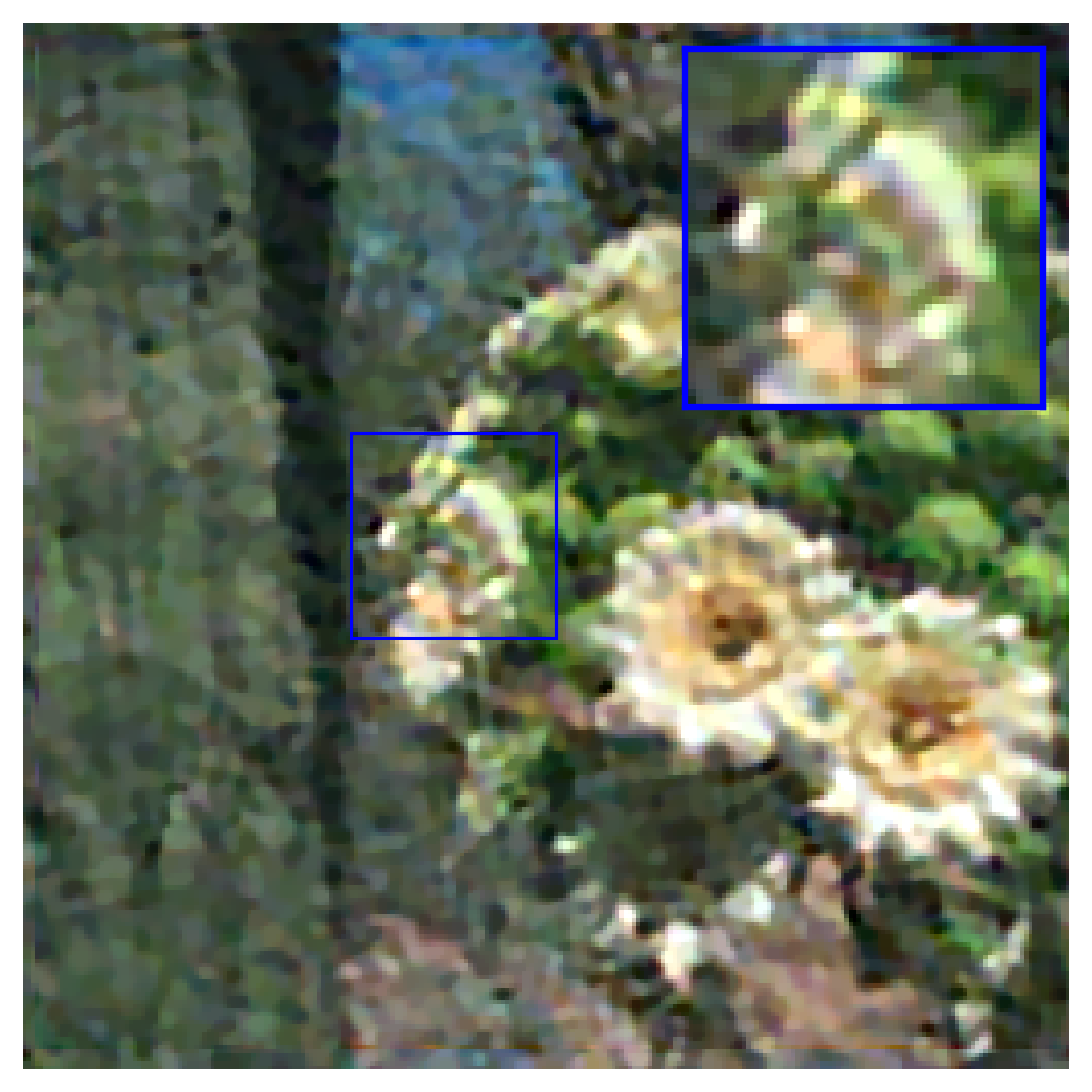}
        \caption{Denoised + $L_2$ + TV \\ ($21.435$ dB \& $0.529$)}
    \end{subfigure}\hfill
    \begin{subfigure}[t]{0.19\textwidth}
        \centering
        \includegraphics[width=\linewidth]{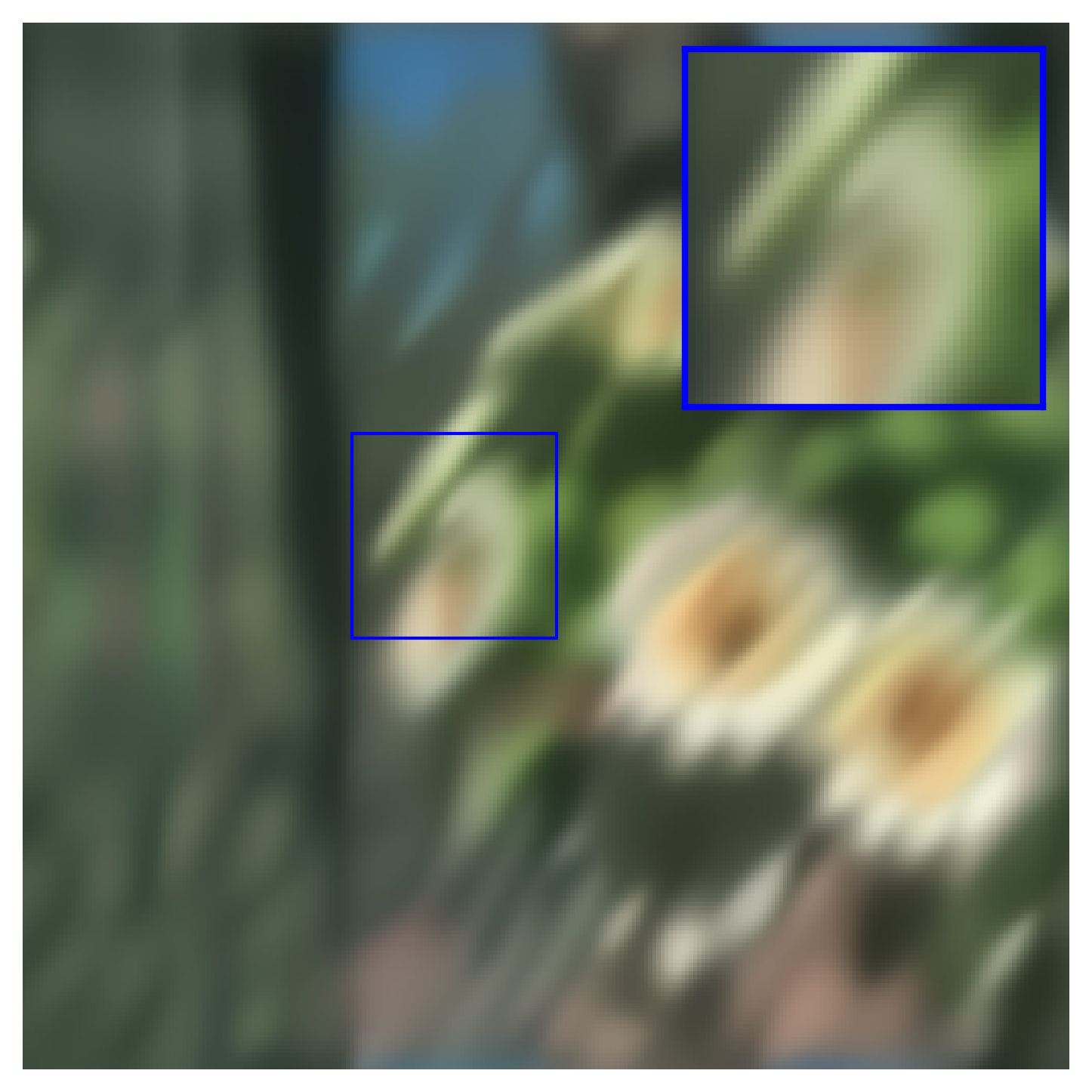}
        \caption{Autotuned IDBP \\ ($19.301$ dB \& $0.424$)}
    \end{subfigure}\hfill
    \begin{subfigure}[t]{0.19\textwidth}
        \centering
        \includegraphics[width=\linewidth]{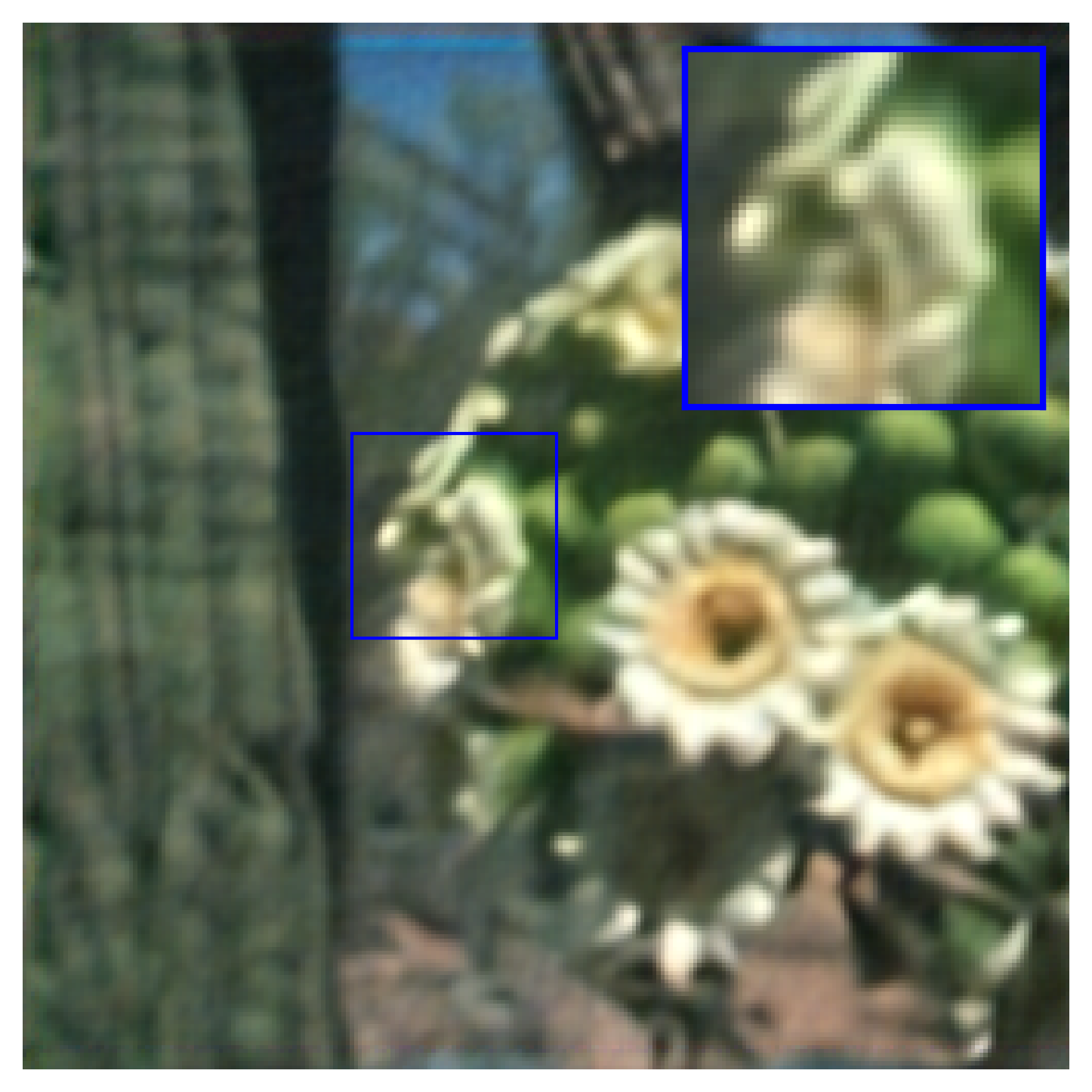}
        \caption{Learned Fidelity + GSDRUNet \\ ($22.681$ dB \& $0.606$)}
    \end{subfigure}\hfill
    \begin{subfigure}[t]{0.19\textwidth}
        \centering
        \includegraphics[width=\linewidth]{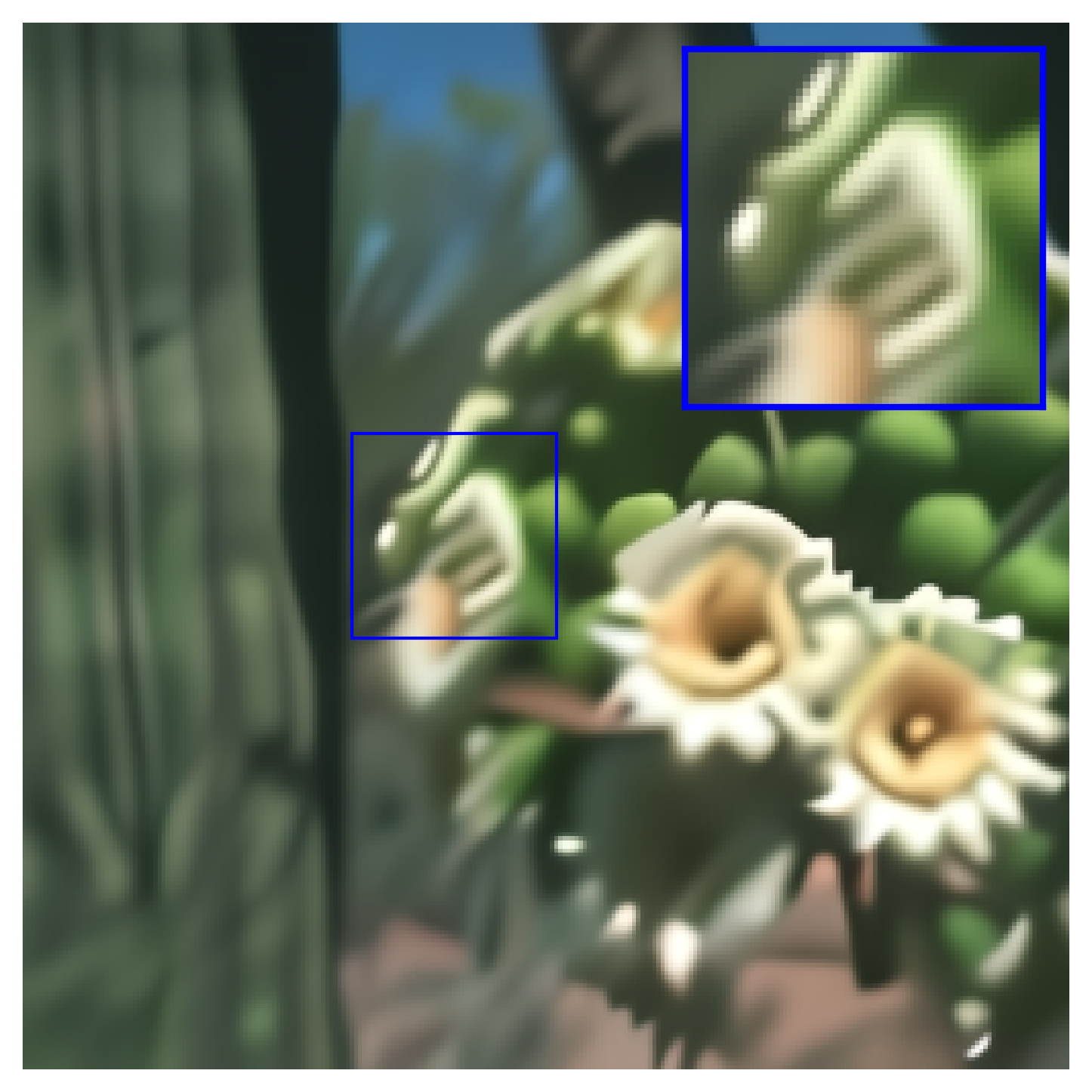}
        \caption{$L_2$ + GSDRUNet \\ ($22.687$ dB \& $0.611$)}
    \end{subfigure}\hfill
    \begin{subfigure}[t]{0.19\textwidth}
        \centering
        \includegraphics[width=\linewidth]{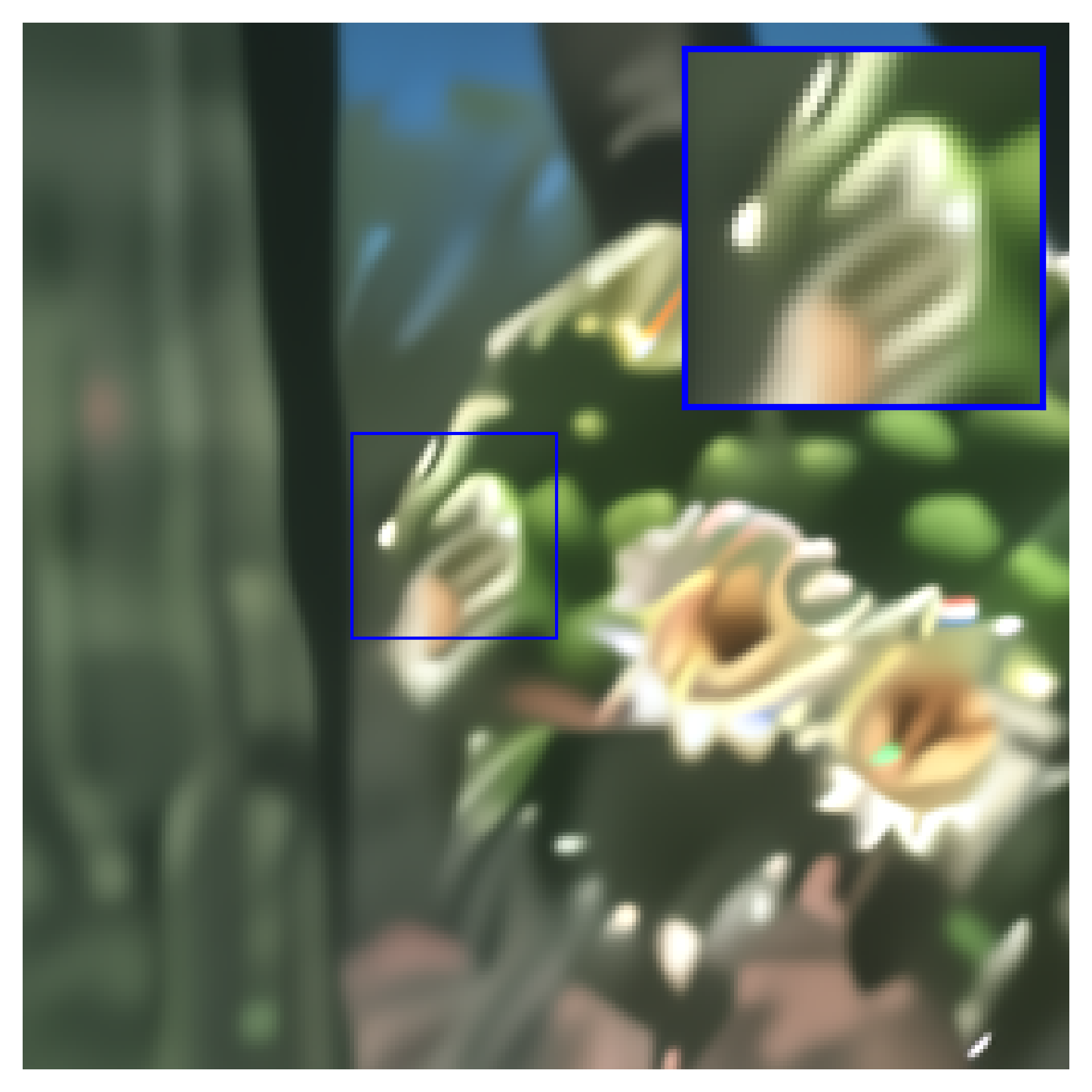}
        \caption{Poisson + GSDRUNet \\ ($21.802$ dB \& $0.550$)}
    \end{subfigure}
\end{figure}

\begin{table}[b!]
    \centering
    \footnotesize
    \caption{CBSD68 deblurring performance under camera shake blur and Poisson noise with $\alpha = 40$ and TV regularizer. Means and standard deviations are reported, with the \textbf{best} and \underline{second-best} methods highlighted. The learned fidelity denoiser was trained with Gaussian blur and Poisson noise with $\alpha = 40$.}
    \label{tab:camera shake blur}
    \hspace{0.25cm}
    \setlength{\tabcolsep}{4pt}
    \renewcommand{\arraystretch}{1.12}
    \resizebox{\textwidth}{!}{%
    \begin{tabular}{@{}l@{\hspace{12pt}}c@{\hspace{12pt}}c@{\hspace{12pt}}c@{\hspace{12pt}}c@{\hspace{12pt}}c@{\hspace{12pt}}c}
        \toprule
        & MPnP 
        & MPnP ($\mu = 10^{-3}$) 
        & MPnP ($\mu = 10^{-4}$)
        & $L_2$
        & Poisson\\
        \midrule
        PSNR & $22.573 \scriptstyle\pm 2.999$ & $\mathbf{22.990 \scriptstyle\pm 2.873}$
        & $\underline{22.946 \scriptstyle\pm 2.861}$
        & $22.567 \scriptstyle\pm 2.848$
        & $20.788 \scriptstyle\pm 2.397$ \\
        SSIM & $0.530 \scriptstyle\pm 0.157$
        & $\mathbf{0.559 \scriptstyle\pm 0.138}$ 
        & $\underline{0.557 \scriptstyle\pm 0.137}$
        & $0.528 \scriptstyle\pm 0.139$
        & $0.409 \scriptstyle\pm 0.090$ \\
        \bottomrule
    \end{tabular}%
   }
\end{table}
We next explored generalization of the trained denoiser to a problem with a camera-shake kernel and Poisson noise with $\alpha = 40$, summarized in Table \ref{tab:camera shake blur}. We observed that MPnP with $\mu = 10^{-3}$ improves PSNR by 0.4 dB compared to MPnP with $\mu =0$, $L_2$ and Poisson data fidelity when combined with TV regularizer. Thus, regularization is beneficial for generalization of the measurement denoiser. 
Figure \ref{fig:Reconstructions_DB_Motionblur} also shows a qualitative change in the reconstructed images. For reconstructions with $L_2$ and Poisson data fidelity combined with TV, we observe typical regularization-induced artifacts.
Similarly, PnP prior produces oversmoothed images. In contrast, MPnP significantly reduces these artifacts, while resulting in the same PSNR. Denoising as pre-processing gives visually sharper results than our TV-based reconstruction but suffers from watercolor artifacts.

\vspace{-1.0em}
\subsubsection*{Computed tomography (CT)}

\begin{table}[t!]
    \centering
    \footnotesize
    \caption{CT reconstruction performance at three Rician noise levels
    ($\sigma$). PSNR and SSIM are reported as mean $\pm$ standard deviation. The measurement denoiser was trained with $\sigma = 0.02$. 
    The \textbf{best} and \underline{second-best} results for each metric
    and noise level are highlighted.}
    \label{tab:CTResults}
    \vspace{0.25cm}
    \setlength{\tabcolsep}{4pt}
    \renewcommand{\arraystretch}{1.12}
    \resizebox{\textwidth}{!}{%
    \begin{tabular}{@{}l@{\hspace{12pt}}cc@{\hspace{12pt}}cc@{\hspace{12pt}}cc@{}}
        \toprule
        \multirow{2}{*}{\textbf{Method}}
        & \multicolumn{2}{c}{$\sigma = 0.01$}
        & \multicolumn{2}{c}{$\sigma = 0.02$}
        & \multicolumn{2}{c}{$\sigma = 0.03$} \\
        \cmidrule(lr){2-3}
        \cmidrule(lr){4-5}
        \cmidrule(lr){6-7}
        & PSNR & SSIM & PSNR & SSIM & PSNR & SSIM \\
        \midrule
        MPnP + TV
        & $\mathbf{24.408 \scriptstyle\pm 2.945}$ & $\mathbf{0.644 \scriptstyle\pm 0.126}$
        & $\mathbf{23.343 \scriptstyle\pm 2.834}$ & $\mathbf{0.581 \scriptstyle\pm 0.139}$
        & $\mathbf{22.810 \scriptstyle\pm 2.558}$ & $\mathbf{0.553 \scriptstyle\pm 0.125}$ \\
        $L_2$ + TV
        & $24.142 \scriptstyle\pm 3.180$ & $0.605 \scriptstyle\pm 0.147$
        & $\underline{23.254 \scriptstyle\pm 2.945}$ & $\underline{0.564 \scriptstyle\pm 0.151}$
        & $\underline{22.731 \scriptstyle\pm 2.341}$ & $\underline{0.551 \scriptstyle\pm 0.118}$ \\
        Rician + TV
        & $\underline{24.325 \scriptstyle\pm 3.252}$ & $\underline{0.615 \scriptstyle\pm 0.151}$
        & $22.981 \scriptstyle\pm 3.070$ & $0.546 \scriptstyle\pm 0.162$
        & $22.240 \scriptstyle\pm 2.927$ & $0.511 \scriptstyle\pm 0.164$ \\
        \bottomrule
    \end{tabular}%
    }
\end{table}
\begin{figure}[b!]
    \centering
    \caption{CT with Rician noise ($\sigma = 0.02$) for all methods. PSNR and SSIM values are reported below each reconstruction.}
    \label{fig: Reconstructions_CT}
    \captionsetup[subfigure]{
        labelformat=simple,
        justification=centering,
        font=tiny,
        labelfont=bf,
        format=plain,
        skip=1pt
    }
    \begin{subfigure}[t]{0.19\textwidth}
        \centering
        \includegraphics[width=\linewidth]{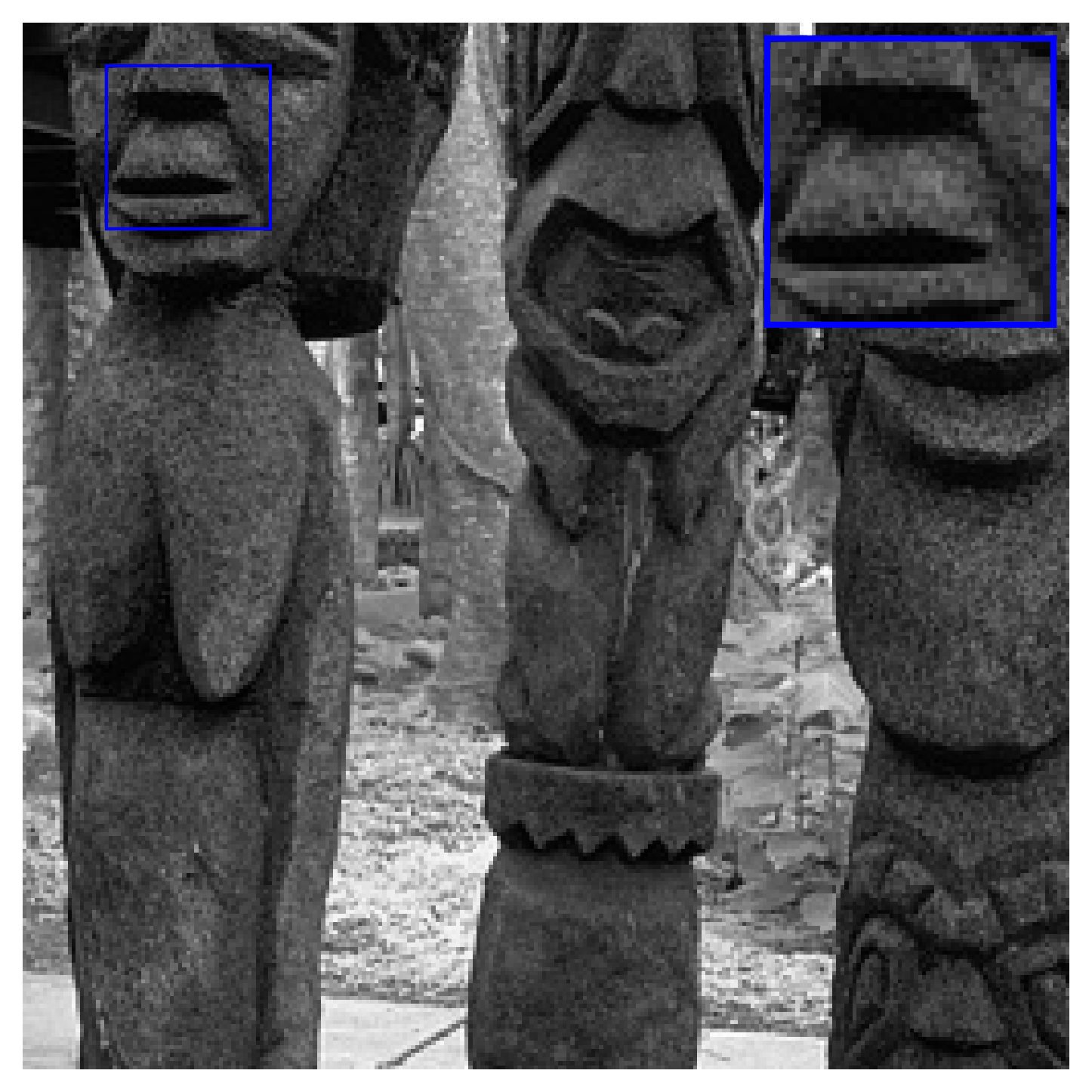}
        \caption{Ground-truth \\ \hfill}
    \end{subfigure}\hfill
    \begin{subfigure}[t]{0.19\textwidth}
        \centering
        \includegraphics[width=\linewidth]{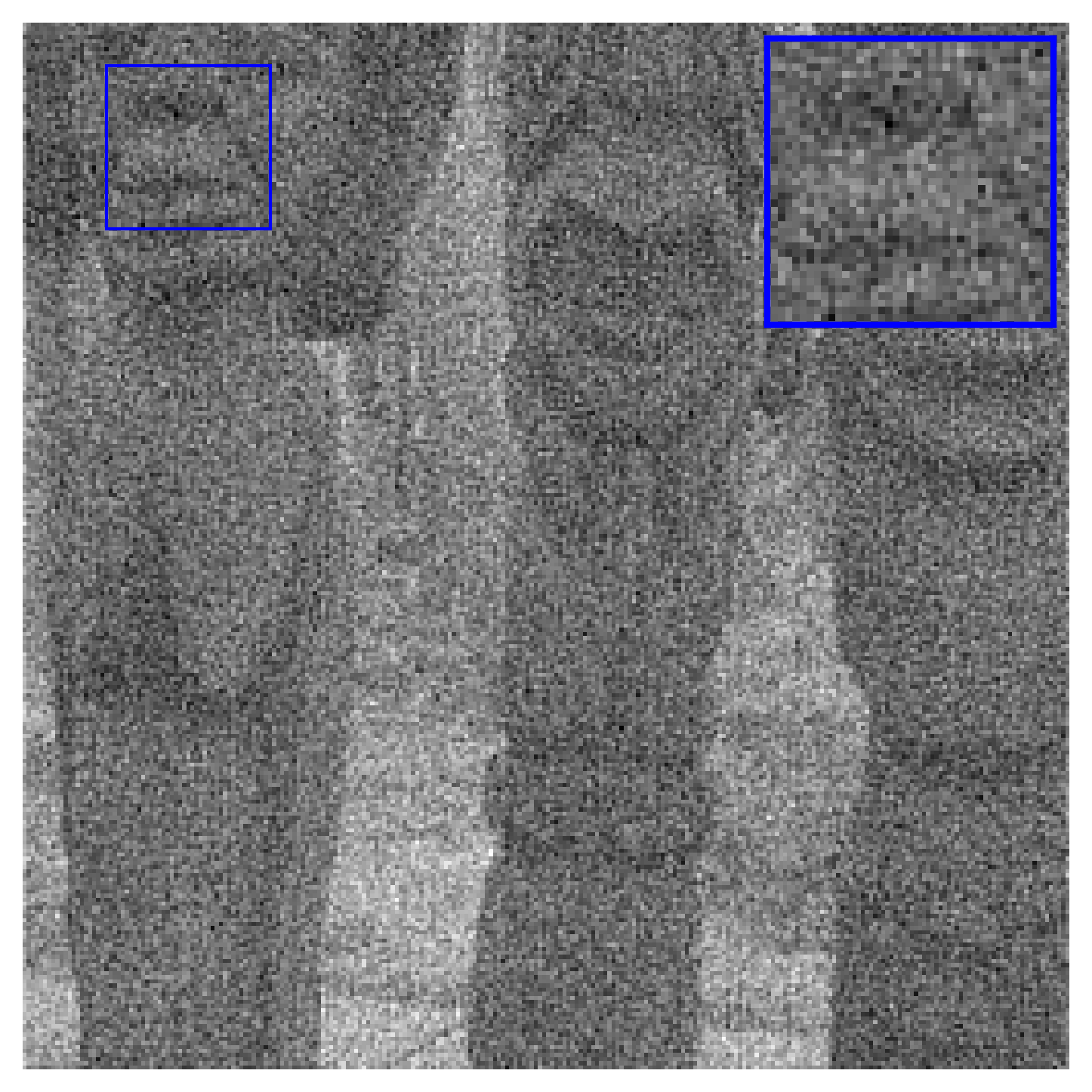}
        \caption{FBP \\ ($13.863$ dB \& $0.174$)}
    \end{subfigure}\hfill
    \begin{subfigure}[t]{0.19\textwidth}
        \centering
        \includegraphics[width=\linewidth]{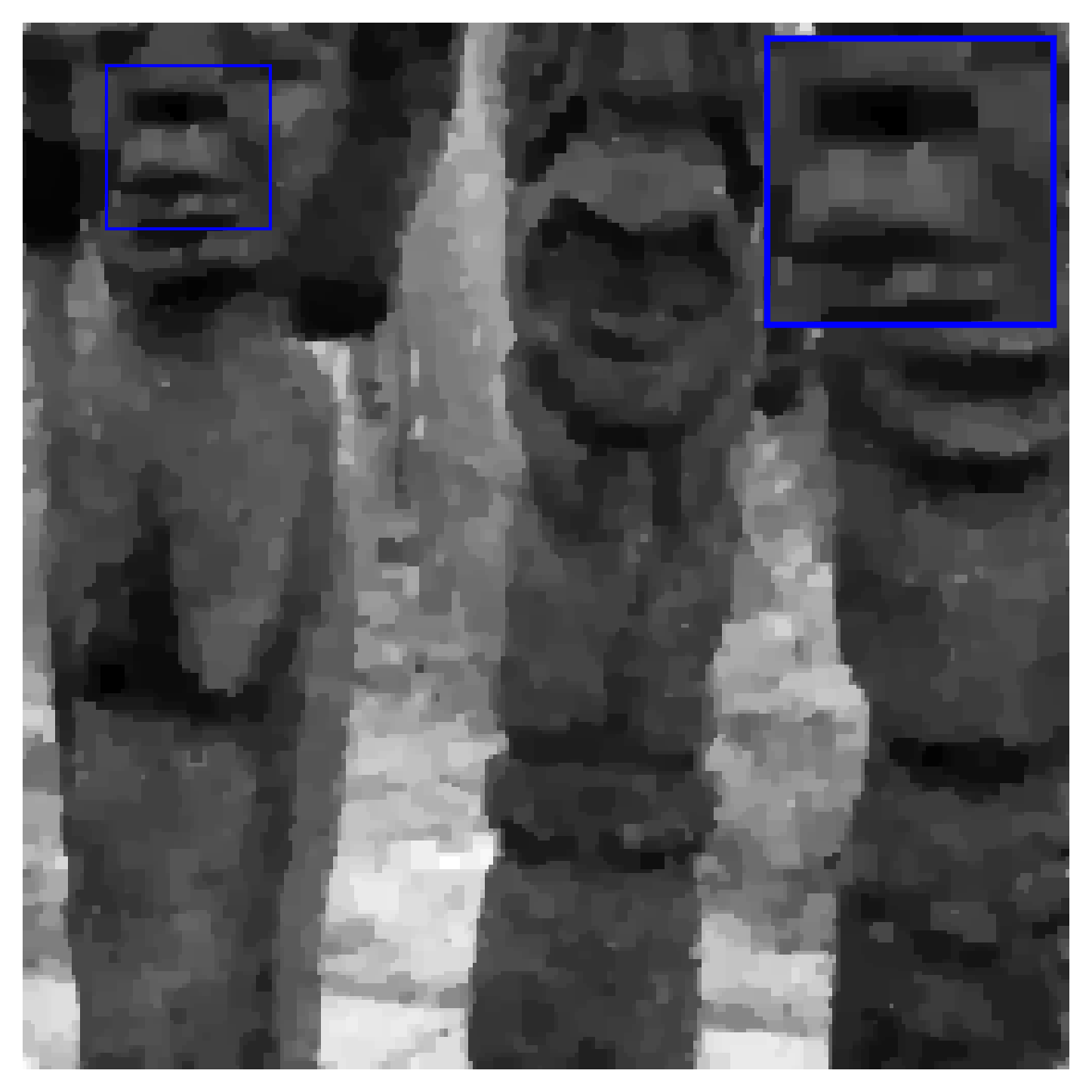}
        \caption{MPnP + TV \\ ($23.224$ dB \& $0.489$)}
    \end{subfigure}\hfill
    \begin{subfigure}[t]{0.19\textwidth}
        \centering
        \includegraphics[width=\linewidth]{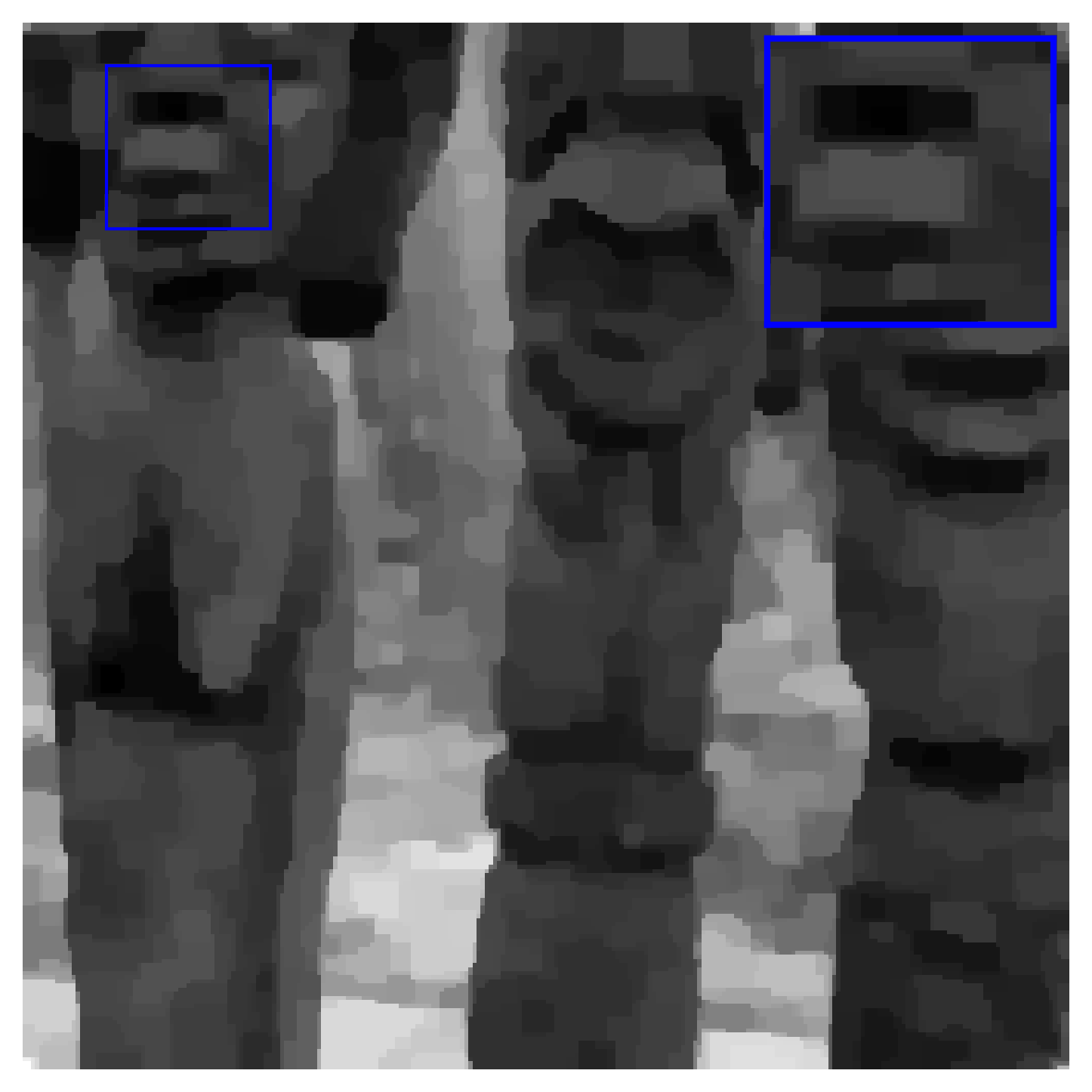}
        \caption{$L_2$ + TV \\ ($22.845$ dB \& $0.448$)}
    \end{subfigure}\hfill
    \begin{subfigure}[t]{0.19\textwidth}
        \centering
        \includegraphics[width=\linewidth]{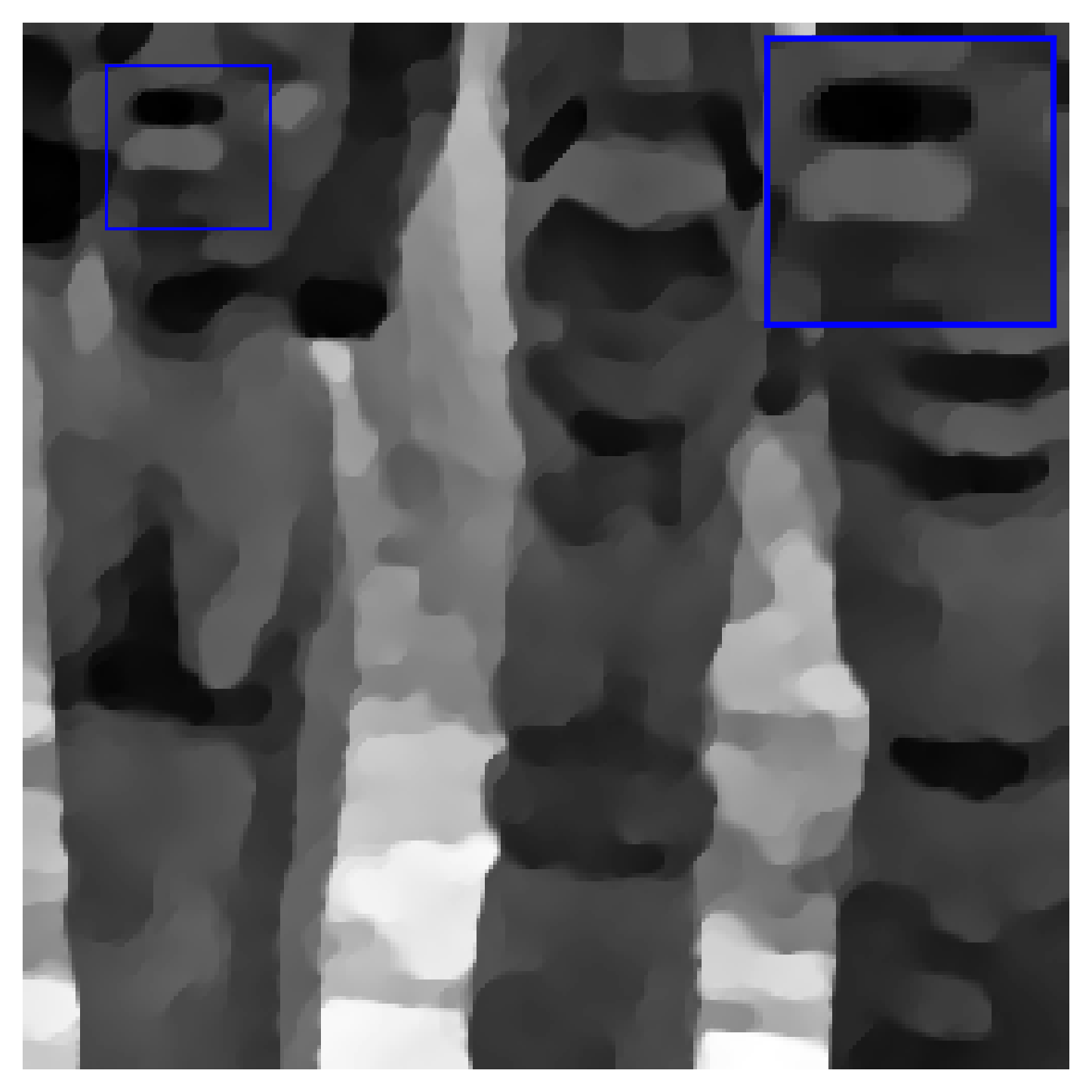}
        \caption{Rician + TV \\ ($22.737$ dB \& $0.431$)}
    \end{subfigure}
\end{figure}

enables non-invasive imaging of internal anatomical structures for the detection of abnormalities. Mathematically, the forward operator $F$ corresponds to the linear integral operator, known as the Radon transform \cite{natterer2001mathematics}. We use its implementation in the \texttt{deepinv} library with 180 angles taken uniformly on $[0,\pi]$.
For this experiment, we generate measurements from natural images in the grayscale DIV2K and CBSD68 datasets and corrupt them with Rician noise
\begin{equation}
    y = \sqrt{(F(x) + \sigma \epsilon_1)^2 + (\sigma\epsilon_2)^2}, 
    \quad \text{where $F(x) \ge 0$},
\end{equation}
with independent $\epsilon_i \sim \mathcal{N}(0,I)$, $i=1,2$. That is, both the real and imaginary parts of the noiseless measurement are corrupted. However, since CT measurements are real-valued, Rician noise is not typical for CT. Thus, this case study only serves to test our approach under a different noise distribution. As for deblurring, we compare against $L_2$ fidelity and the data fidelity of the Rice distribution \cite{GTV2016}
\begin{equation}
    \ell(F(x), y; \sigma) = \frac{y^2 + F(x)^2}{2\sigma^2} - \log I_0\left(\frac{y F(x)}{\sigma^2} \right),
\end{equation}
where $I_0$ denotes the modified Bessel function of the first kind. For optimization, we use the approximate version from \cite{GTV2016}. Examples of reconstruction are shown in Figure \ref{fig: Reconstructions_CT}, where we observe qualitative and quantitative improvements similar to those observed in the deblurring problem. Quantitative results are summarized in Table~\ref{tab:CTResults}. 

\subsection{Non-linear Inverse Problem: Phase retrieval}
In phase retrieval, we aim to reconstruct the unknown signal $x \in \mathbb{C}^d$ from the magnitudes of its linear transform. 
In this example, we consider a specific transform known as coded diffraction patterns (CDP), for which  
the noiseless diffraction patterns are modeled by 
\begin{align} \label{eq: CDP_Operator}
    F = (F_1, \ldots, F_L), \quad  F_{j}(x)  = \left| \mathcal{F} \diag(w_j) x \right| 
    \quad \text{for } j = 1,\dots,L.
\end{align}
where absolute value is taken entrywise, $\mathcal{F}$ denotes the two-dimensional discrete Fourier transform and 
$\diag(w_j)$ is a diagonal matrix with a mask $w_j \in \mathbb C^d$ on its main diagonal.
Thus, noiseless measurements are the reciprocal-space amplitudes of the signal $x$ modulated by the mask $w_j$. 

The unique reconstruction from 
\eqref{eq: CDP_Operator} is only possible up to a global phase factor, i.e., $\alpha x$ is also a solution for any $\alpha \in \mathbb C$ with $|\alpha|=1$. With this convention, a unique recovery is achieved for generic linear transforms if $m = Ld \ge 4(d-1)$ \cite{CE+2015}. More specifically, for CDP with random masks, early results \cite{ECX2013} showed that $L = \mathcal O(\log^4 d)$ is sufficient, which was later improved to $L = \mathcal O(\log^2 d)$ in \cite{gross2017improved} and recently to $L = \mathcal O(\log d)$ in \cite{huang2026phaselift}. This number of masks is order-optimal, as shown in \cite{bandeira2014phase}.
For our experiments, we use $L=4$ and consider three mask designs, namely, uniformly random, octanary, and ternary masks, as detailed in \cite{ECX2013}.

\begin{table}[b!]
\centering
\caption{Results of CDP reconstruction using PnP with a measurement denoiser, over three different mask types. PSNR of amplitudes and phases (dB), are reported over three different noise levels. The \textbf{best} results for each noise level and mask type are highlighted.}
\setlength{\tabcolsep}{1.5pt}
\renewcommand{\arraystretch}{1.05}
\vspace{5pt}
\resizebox{\textwidth}{!}{%
\begin{tabular}{l@{\hspace{0.15cm}}l@{\hspace{0.45cm}}
c@{\hspace{0.25cm}}c@{\hspace{0.35cm}}
c@{\hspace{0.25cm}}c@{\hspace{0.35cm}}
c@{\hspace{0.25cm}}c@{\hspace{0.35cm}}}
\toprule
\multirow{3}{*}{Mask} & \multirow{2}{*}{Algorithm} &
\multicolumn{2}{c}{$\alpha = 10$ (SNR: $26.71$)} & 
\multicolumn{2}{c}{$\alpha = 20$ (SNR: $20.21$)} & 
\multicolumn{2}{c}{$\alpha = 30$ (SNR: $16.76$)} \\
\cmidrule(lr){3-4} \cmidrule(lr){5-6} \cmidrule(lr){7-8}
& & PSNR$_a$ & PSNR$_\varphi$ & PSNR$_a$ & PSNR$_\varphi$ & PSNR$_a$ & PSNR$_\varphi$  \\
\midrule
\multirow{2}{*}{{Random}} & MPnP + TV 
& {$\mathbf{33.633 \scriptstyle\pm 3.501}$} & {$\mathbf{36.794 \scriptstyle\pm 4.371}$} 
& $\mathbf{31.012 \scriptstyle\pm 1.972}$ & $\mathbf{34.411 \scriptstyle\pm 3.962}$ 
& $\mathbf{28.978 \scriptstyle\pm 1.124}$ & $\mathbf{32.328 \scriptstyle\pm 3.887}$ \\
& AF + TV
& $30.427 \scriptstyle\pm 2.508$& $33.436 \scriptstyle\pm 3.011$ 
& $29.465 \scriptstyle\pm 2.528$ & $32.282  \scriptstyle\pm 2.802$ 
& $28.066 \scriptstyle\pm 2.407$ & $30.901 \scriptstyle\pm 2.852$ \\
& Denoised + AF + TV
& $31.117 \scriptstyle\pm 2.030 $& $34.187 \scriptstyle\pm 2.798$ 
& $30.447 \scriptstyle\pm 1.963$ & $33.946  \scriptstyle\pm 2.771$ 
& $28.248 \scriptstyle\pm 2.061$ & $31.896 \scriptstyle\pm 2.787$ \\
\midrule
\multirow{3}{*}{{Octanary}} & MPnP + TV  
&$\mathbf{33.120 \scriptstyle\pm 3.050}$ & $\mathbf{36.371 \scriptstyle\pm 4.235}$  
& $\mathbf{30.889 \scriptstyle\pm 1.537}$ & $\mathbf{33.989 \scriptstyle\pm 3.223}$ 
& $\mathbf{28.576 \scriptstyle\pm 1.742}$ & $\mathbf{31.496 \scriptstyle\pm 3.736}$   \\
& AF + TV
& $29.813 \scriptstyle\pm 2.573$ & $32.389 \scriptstyle\pm 2.837$ 
&$28.899 \scriptstyle\pm 2.435$ & $31.993 \scriptstyle\pm 2.735$ 
&$27.325 \scriptstyle\pm 2.584$ & $30.402 \scriptstyle\pm 2.836$
 \\ 
 & Denoised + AF + TV
& $30.107 \scriptstyle\pm 2.301$& $33.463 \scriptstyle\pm 2.826$ 
& $29.542 \scriptstyle\pm 2.209$ & $33.243  \scriptstyle\pm 2.779$ 
& $27.363 \scriptstyle\pm 2.299$ & $31.153 \scriptstyle\pm 2.822$ \\
\midrule
\multirow{3}{*}{{Ternary}} & MPnP + TV
& $\mathbf{30.571 \scriptstyle\pm 1.680}$ & $\mathbf{33.560 \scriptstyle\pm 3.233}$ 
& $\mathbf{28.033 \scriptstyle\pm 1.579}$ & $\mathbf{31.130 \scriptstyle\pm 3.273}$ 
& $\mathbf{26.272 \scriptstyle\pm 1.651}$ & $\mathbf{29.552 \scriptstyle\pm 3.073}$ \\
 & AF + TV
 & $29.903 \scriptstyle\pm 2.636$ & $32.492 \scriptstyle\pm 2.843$ 
 & $26.035 \scriptstyle\pm 2.670$ & $28.972 \scriptstyle\pm 2.903$ 
 & $23.010\scriptstyle\pm 2.711$ & $26.199 \scriptstyle\pm 2.956$
 \\
 & Denoised + AF + TV
& $29.014{\scriptstyle\pm 2.983}$ 
& $32.716{\scriptstyle\pm 4.679}$
& $26.690 \scriptstyle\pm 2.393$ & $30.511  \scriptstyle\pm 2.850$ 
& $25.928 \scriptstyle\pm 2.243$ & $28.926 \scriptstyle\pm 2.800$ \\
\bottomrule
\end{tabular} %
}
\label{Tab: CDIresult}
\end{table}

Following \cite{DH+2024}, we construct complex-valued images from the DIV2K and CBSD68 datasets by scaling the blue channel to $[-\pi, \pi]$ with a random global phase shift to define the phase, and taking the mean of the red and green channels for the amplitude. 
We generate measurements that are corrupted with Shot noise \cite{DH+2024} given by
\begin{equation*}
    y_j^2 = F^2_j(x) + \alpha \operatorname{diag}( F_{j}^2(x)) \epsilon_j, \quad j=1,\dots, m,
\end{equation*}
where$\epsilon_j \sim \mathcal{N}(0, I)$ are i.i.d.  This can be considered as an approximation of the Poisson noise model $\tfrac{y_j^2}{\alpha^2} \sim \mathcal{P}\left(\tfrac{\vert \mathcal{F}\operatorname{diag}(w_j)x \vert^2}{\alpha^2}\right)$. We consider three values $\alpha\in\{10,20,30\}$ with corresponding SNR (dB) values $26.71$, $20.21$ and $16.76$ of generated measurements, averaged over all mask types. Our denoiser is trained to denoise a  single image and thus applied independently to each of $L$ diffraction patterns $y_j$.
We compare our approach against a gradient descent, known in phase retrieval as Amplitude Flow (AF) \cite{W2016,XS+2018}, combined with TV regularizer, optimized via the unaccelerated forward-backward splitting scheme \cite{GYC2022}. For all experiments, the regularization parameter is fine-tuned on a validation set to maximize the PSNR on the reconstructed amplitudes.  

\begin{figure}[t!]
\centering
\caption{Comparison of reconstruction results for two test images in CDP with measurements generated from ternary mask and corrupted by Shot Noise ($\alpha = 30$).}
\begin{subfigure}{0.2845\textwidth}
    \includegraphics[width=\textwidth]{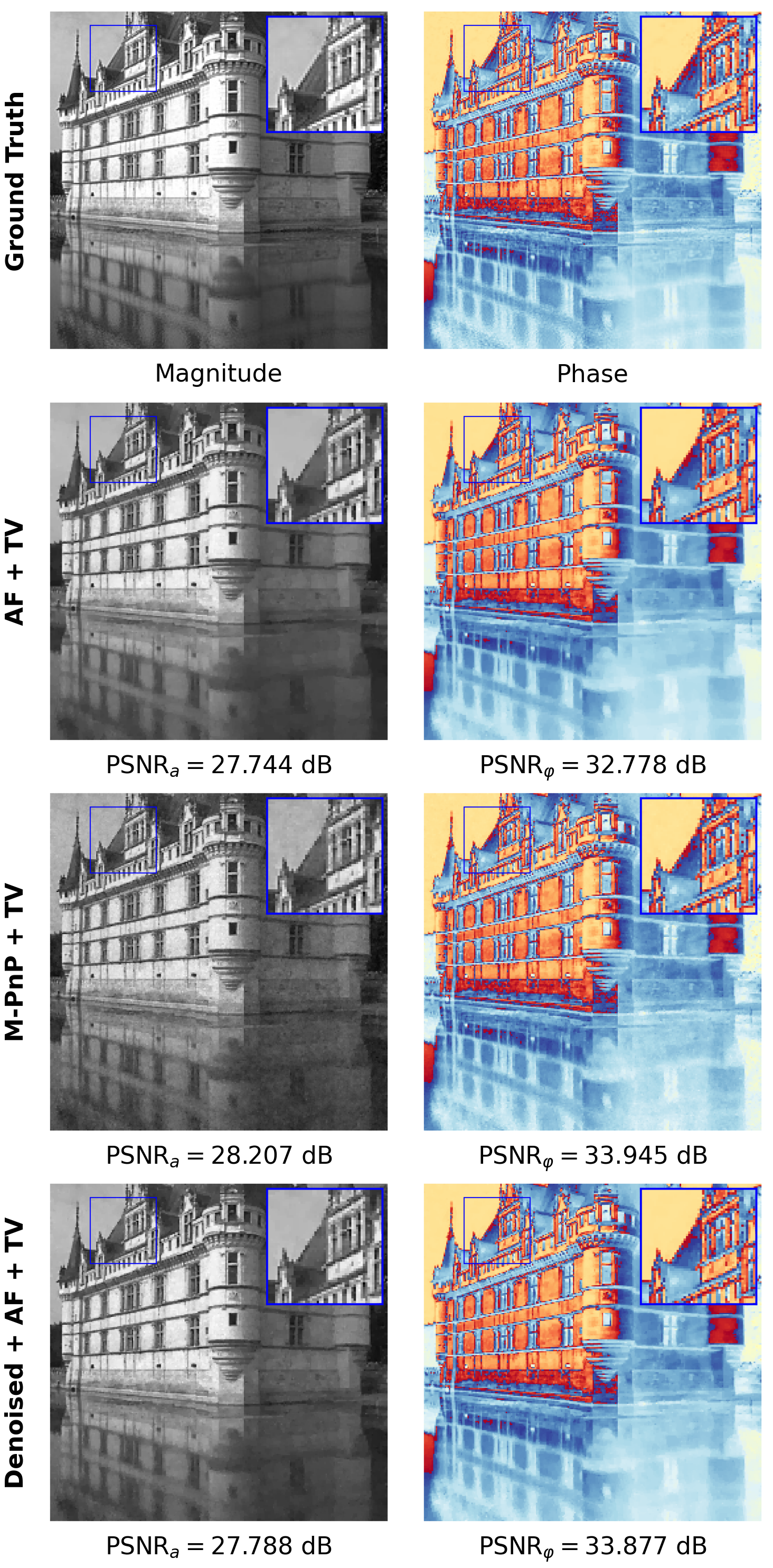}
    \caption{Octanary mask.}
\end{subfigure}~\hspace{0.25cm}
\begin{subfigure}{0.27\textwidth}
    \includegraphics[width=\textwidth]{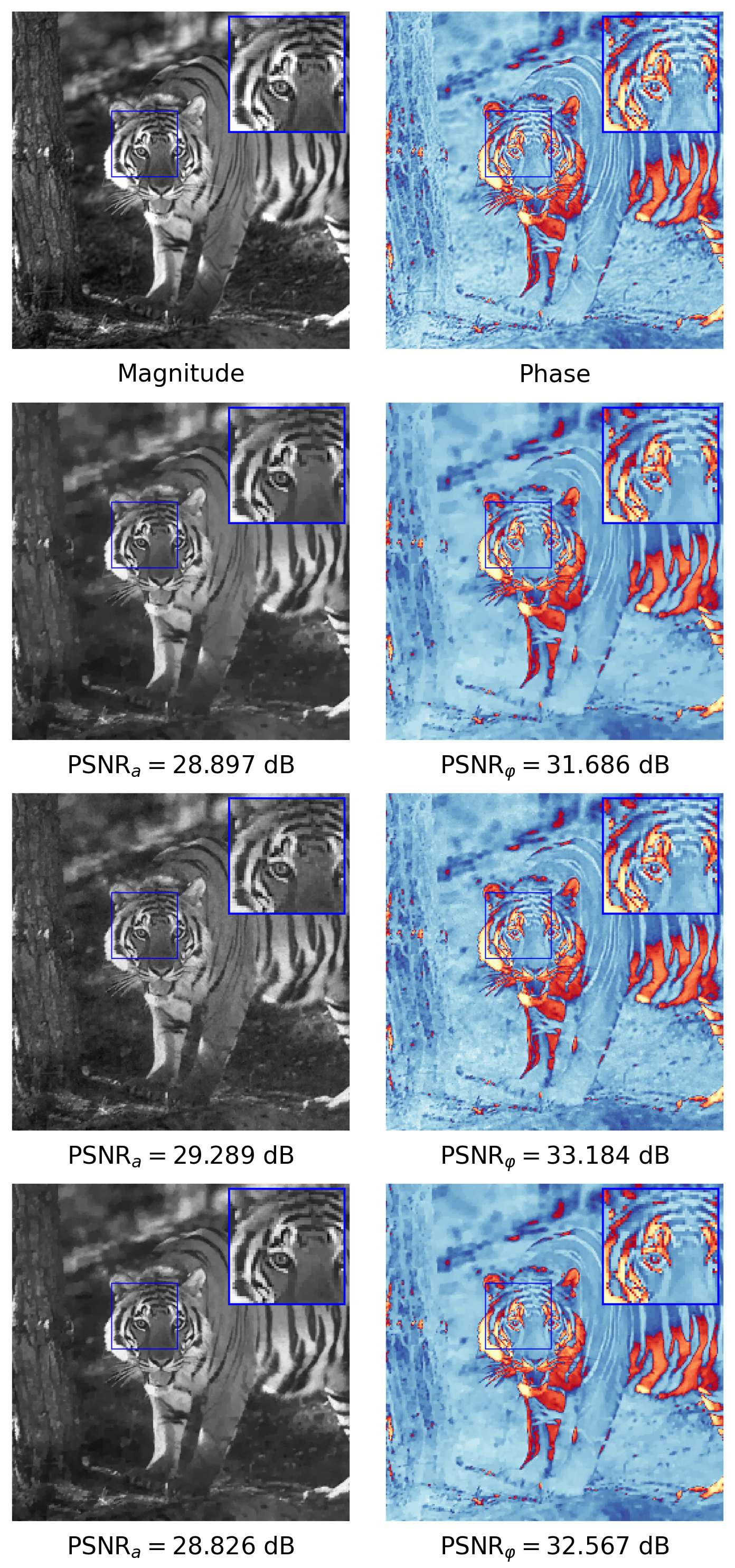}
    \caption{Random mask.}
\end{subfigure}~\hspace{0.25cm}
\begin{subfigure}{0.27\textwidth}
    \includegraphics[width=\textwidth]{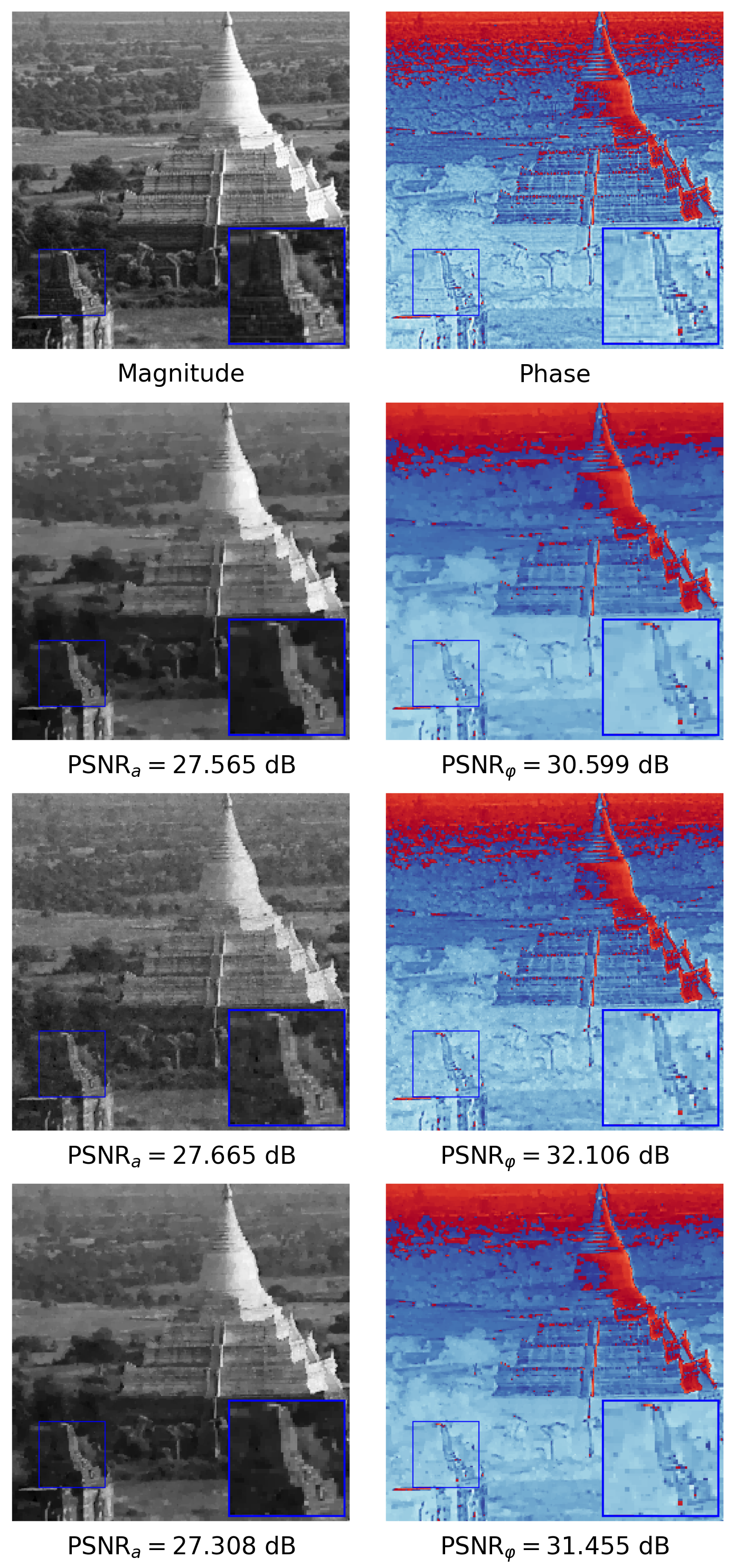}
    \caption{Ternary mask.}
\end{subfigure}
\label{fig: CDP Examples}
\end{figure}

The PSNR for the reconstructed magnitudes and phases is summarized in Table \ref{Tab: CDIresult}. We observe that MPnP improves reconstruction quality for both magnitudes and phases by 1-3 dB. Figure \ref{fig: CDP Examples} shows an example of reconstruction, where we again observe that MPnP reduces regularization artifacts. 

\section{Conclusion} \label{section: Conclusion}
In this paper, we proposed the measurement Plug-and-Play (MPnP) for learning the data fidelity term in variational inverse problems. That is, we utilize the abundance of measurements, in particular clean measurements which can be obtained by extended exposure time, positioning our setting between completely supervised and completely self-supervised learning. This circumvents the lack of high-quality reconstructions and leverages the abundance of measurements. By training a gradient-step measurement denoiser and incorporating it into the variational reconstruction, we obtained a data-driven algorithm with convergence guarantees. Our proof-of-concept numerical studies show that our algorithm improves the reconstruction for deblurring, computed tomography, and phase retrieval, both quantitatively and qualitatively. In the future, we aim to train denoisers in a self-supervised fashion \cite{tachella2026self} to remove the dependency on noiseless measurements. Another possible direction is to explore other network architectures incorporating experimental metadata.       

\begin{credits}
\subsubsection{\ackname} 
TDN acknowledges funding by Deutsche Forschungsgemeinschaft
(DFG, German Research Foundation), project 572825596. The authors gratefully acknowledge the computing time granted by the
Resource Allocation Board and provided on the supercomputer Emmy/Grete
at NHR-Nord@Göttingen as part of the NHR infrastructure. The
calculations for this research were conducted with computing resources
under the project nhr\_ni\_starter\_29201.
GS acknowledges funding as CNRS Fellows Ambassador (2026-2028).
\end{credits}

\bibliographystyle{splncs04}
\bibliography{new_bib}
\end{document}